\pdfoutput=1
\documentclass[10pt]{article}

\usepackage[preprint]{tmlr}

\usepackage[utf8]{inputenc}
\usepackage{microtype}
\usepackage{amsmath,amssymb,amsfonts,amsthm,mathtools}
\usepackage{bm}
\usepackage{booktabs}
\usepackage{multirow}
\usepackage{tabularx}
\usepackage{array}
\usepackage{xcolor}
\usepackage{graphicx}
\usepackage{float}
\usepackage{flafter}
\usepackage[section]{placeins}
\usepackage{enumitem}
\usepackage{url}
\usepackage[colorlinks=true,linkcolor=blue!55!black,citecolor=blue!55!black,urlcolor=blue!55!black]{hyperref}

\newtheorem{proposition}{Proposition}

\newcommand{\ATSA}{ATSA}
\newcommand{\SourceEnc}{\mathcal{E}_{\mathrm{src}}}
\newcommand{\ProcLib}{\mathcal{P}}
\newcommand{\MemCell}{\mathcal{M}}
\newcommand{\SensoryBank}{\mathcal{S}}
\newcommand{\SubstepMoE}{\mathcal{B}_{\mathrm{moe}}}
\newcommand{\ReaderGist}{\mathcal{R}_{\mathrm{gist}}}
\newcommand{\ReaderFov}{\mathcal{R}_{\mathrm{fov}}}
\newcommand{\sg}{\operatorname{sg}}
\newcommand{\RMSNorm}{\operatorname{RMSNorm}}
\newcommand{\TopK}{\operatorname{TopK}}
\newcommand{\Softmax}{\operatorname{Softmax}}
\newcommand{\ulp}{\operatorname{ulp}}

\newcolumntype{Y}{>{\raggedright\arraybackslash}X}
\newcolumntype{L}[1]{>{\raggedright\arraybackslash}p{#1}}

\makeatletter
\newcommand{\RepoURL}{%
  \if@accepted
    \url{https://github.com/xxxxkkkqq/ATSA}%
  \else
    \texttt{[anonymized repository URL]}%
  \fi
}
\makeatother

\title{Decoupling Sequence Reading from Target-Selective Latent Recurrence via Asymmetric Two-Sweep Modeling}

\author{\name Keqin Xie \email xiekeqin30@gmail.com \\
      \addr Independent Researcher \\
      Suzhou, China}

\def\month{12}
\def\year{2026}
\def\openreview{\url{https://openreview.net/forum?id=XXXX}}

\makeatletter
\if@preprint
\fi
\makeatother

\begin{document}

\maketitle

\begin{abstract}
Standard autoregressive sequence models tie context reading and target computation together inside a single uniform stack, forcing memory and compute to scale symmetrically across long histories and prediction frontiers. Homogeneous looped Transformers relax fixed depth through weight reuse, yet they repeat full-sequence passes and overwrite their shared residual workspace across iterations. We introduce the \textbf{Asymmetric Two-Sweep Architecture (\ATSA{})}, a backbone-agnostic paradigm that separates linear-time sequence reading and exclusive prefix maintenance from target-selective latent refinement. In \ATSA{}, Pass~1 processes all $N$ tokens once through a linear-time recurrent encoder, a dense latent sweep over a shared procedure library, and an exclusive FP32 prefix memory; Pass~2 gathers only the $M \ll N$ target positions and re-executes the same procedure weights conditioned on prefix memory alongside a Pass-2-only sparse Mixture-of-Experts bank. Theoretically, we prove a \texttt{bfloat16} stagnation bound showing why prefix memory requires FP32 accumulation and show that convexly pooled shared-weight multi-workspace branches incur collinear terminal gradients---a collapse confirmed empirically ($W{=}3$ cosine similarity $0.99895$). In a matched $124\text{M}$ from-scratch study ($1.0\text{B}$ FineWeb-Edu tokens), \ATSA{} outperforms a modernized Transformer by $1.67$ FineWeb-Edu PPL, $2.74$ WikiText-103 PPL, $4.31$ PPL on $2\times$ length extrapolation, and $+2.4$ pp on LAMBADA while tracking an identical $3{:}1$ single-pass hybrid within $0.19$ PPL at fewer parameters (with Sweep~2 contributing $-9.62$ PPL). At $0.88\text{B}$ scale, Sweep-2-only MoE develops growing causal reliance under \texttt{Experts-Off} interventions, post-RL verifiable accuracy doubles ($6.0\% \to 13.4\%$) with $75.0\%$ unseen-harness agentic transfer, and our \textbf{Two-Sweep Jacobian Lens} demonstrates $93.5\%$--$100.0\%$ cross-sweep causal edit survival (vs.\ $18.7\%$ in homogeneous loops) while diagnosing why fixed memory gain $\alpha{=}0.1$ caps prefix-slot amplitude. Exact streaming primitives further sustain zero-offload $256\text{K}$-token training and $5.44\times$--$5.67\times$ faster margin-verified decoding on a single $16\,\text{GiB}$ GPU.
\end{abstract}


\section{Introduction}
\label{sec:intro}

Autoregressive language modeling combines two structurally asymmetric computational tasks. The first is \emph{sequence reading and state maintenance}: ingesting an arbitrarily long history of $N$ context tokens, extracting salient evidence, and maintaining a causally valid summary of prior state transitions. The second is \emph{target-selective refinement}: allocating iterative latent computation and specialized parameter capacity at the $M \ll N$ supervised target positions during training, or at the single autoregressive frontier ($M{=}1$) during generation.

In standard Transformers \citep{vaswani2017attention} and existing linear-attention hybrids \citep{gu2023mamba,de2024griffin,yang2025gated}, these two roles remain tightly coupled inside a single uniform forward pass. Increasing model depth or capacity to strengthen prediction at target positions proportionally inflates the computational and memory footprint of reading every preceding context token. Conversely, homogeneous looped and recurrent-depth Transformers \citep{dehghani2019universal,geiping2025scaling,huang2026looped} decouple depth from parameter count by re-applying shared layers, but introduce two new bottlenecks: iterating uniformly over all $N$ positions scales reading cost linearly with loop count, and recent Jacobian-lens analyses reveal that homogeneous recurrence repeatedly overwrites its own global workspace across iterations, causing causal edits in earlier loops to vanish before final readout \citep{wang2026looped}.

In this paper, we ask whether sequence reading and latent recurrence should instead be \emph{structurally asymmetric}. Viewing sequence modeling through the lens of state-transition tables and computation graphs suggests a clean separation of responsibilities. A fast, linear-time reading pass should traverse the context once to populate an immutable causal key--value archive and update a compact, strictly causal state table; a second, iterative refinement pass should operate \emph{only} on target positions, querying both the read-only archive and the prefix state table without re-reading the sequence or duplicating the KV cache.

We realize this principle in the \textbf{Asymmetric Two-Sweep Architecture (\ATSA{})}, a general architectural framework applicable both to models trained from scratch and to scaled instances initialized via weight-preserving transfer from pretrained hybrid backbones. \ATSA{} partitions an $L$-layer hybrid sequence model into an $O(N)$ recurrent Source Encoder $\SourceEnc$ and a compact shared Procedure Library $\ProcLib$ executed twice under distinct computational roles:
\begin{enumerate}[leftmargin=1.4em,itemsep=2pt,topsep=3pt]
    \item \textbf{Pass~1 (Dense Reading and Prefix Archiving):} $\SourceEnc$ encodes all $N$ tokens in linear time, projects a single shared causal KV archive for $\ProcLib$, executes a dense latent Sweep~1 over all $N$ positions, and accumulates an exclusive, segmented \textbf{FP32 Prefix Memory} $\MemCell$ that summarizes strictly preceding episode states without future leakage.
    \item \textbf{Pass~2 (Target-Selective Refinement with Dedicated Sparse Capacity):} Pass~2 gathers only the $M \ll N$ target indices, injects the exclusive prefix summary from $\MemCell$, and re-executes the \emph{same} weights $\ProcLib$ against the shared archive in parallel with a \textbf{Sweep-2-only auxiliary-loss-free SwiGLU MoE bank} ($\SubstepMoE$). Because $\SubstepMoE$ activates exclusively on target positions, it expands reasoning capacity while adding zero FLOPs to context reading.
\end{enumerate}

Designing this asymmetric two-sweep computation graph exposed two fundamental failure modes that we analyze theoretically and resolve constructively. First, exponential-moving-average prefix states updated in \texttt{bfloat16} suffer exact rounding stagnation whenever write rates fall below $\beta \approx 2^{-9}$, motivating an exclusive FP32 prefix scan and exact reverse adjoint (Proposition~\ref{prop:stagnation}). Second, expanding Pass~2 through $W{>}1$ parallel latent workspaces sharing the same procedure weights fails to yield diverse trajectories: we prove that convex terminal pooling induces collinear loss gradients across shared-weight branches (Proposition~\ref{prop:collapse}) and confirm empirically that $W{=}3$ collapses to $0.99895$ cosine similarity with no accuracy gain. Replacing activation duplication ($W{=}3$) with a single workspace ($W{=}1$) plus conditionally routed sparse parameters ($\SubstepMoE$) eliminates collapse and yields growing causal reliance across long-context curricula.

Finally, because studying latent recurrence in isolation requires evaluating models without explicit textual scratchpads (chain-of-thought), a natural concern arises: does scratchpad-free latent computation remain opaque? Drawing on recent mathematical foundations of the Jacobian Lens \citep{ostrow2026mathematical,wang2026looped,wang2026mamba}, we introduce a zero-training \textbf{Two-Sweep Jacobian Lens} that projects ATSA's decoupled Sweep-1 states and explicit $\MemCell$ slots directly to output space and measures cross-sweep causal edit survival via sign-guarded steering.

\paragraph{Contributions.}
Our main contributions are as follows:
\begin{itemize}[leftmargin=1.4em,itemsep=2pt,topsep=3pt]
    \item \textbf{Asymmetric Two-Sweep Paradigm (\S\ref{sec:method}):} A backbone-agnostic architecture decoupling linear-time sequence reading, shared causal archiving, and exclusive FP32 prefix memory (Pass~1) from target-selective latent refinement with Sweep-2-only sparse MoE capacity (Pass~2).
    \item \textbf{Analytical Diagnostics and Falsification (\S\ref{sec:method}, \S\ref{sec:exp_scaled}):} Formal proofs of \texttt{bfloat16} EMA memory stagnation (Proposition~\ref{prop:stagnation}) and collinear gradient collapse under shared-weight multi-workspace pooling (Proposition~\ref{prop:collapse}), backed by controlled $W{=}1$ vs.\ $W{=}3$ falsification and \texttt{Experts-Off} causal MoE interventions.
    \item \textbf{Controlled From-Scratch and Scaled Evaluation (\S\ref{sec:exp_124m}, \S\ref{sec:exp_scaled}):} A matched three-way $124\text{M}$ pretraining study isolating \ATSA{}'s inductive bias from modern Transformer and single-pass hybrid controls on identical data, paired with a $0.88\text{B}$ weight-preserving transfer and reinforcement-learning study.
    \item \textbf{Two-Sweep Jacobian Lens (\S\ref{sec:exp_jlens}):} A mechanistic probing framework testing whether \ATSA{}'s explicit additive prefix memory preserves unwritten intermediate concepts and cross-sweep causal interventions better than overwritten homogeneous loops.
    \item \textbf{Single-GPU $256\text{K}$ Exact Systems Stack (\S\ref{sec:method_systems}, \S\ref{sec:exp_systems}):} Exact streaming primitives sustaining zero-offload $256\text{K}$-token training inside $16\,\text{GiB}$ VRAM ($14.46$--$14.76\,\text{GiB}$ peak allocated, $0\,\text{B}$ host swap) and CUDA-Graph decoding with adaptive FP32 margin verification achieving $5.44\times$--$5.67\times$ speedup over uncached recomputation.
\end{itemize}
All source code, custom Triton kernels, $124\text{M}$ pretraining/evaluation scripts, and the Two-Sweep Jacobian Lens suite are publicly released under Apache-2.0 at \RepoURL{} (repository guide in Appendix~\ref{app:code}).

\section{Related Work}
\label{sec:related}

\paragraph{Linear-Time and Hybrid Sequence Architectures.}
Quadratic self-attention bottlenecks long-context modeling, motivating linear-time recurrent and state-space architectures such as RWKV \citep{peng2023rwkv}, Mamba \citep{gu2023mamba}, and Gated Delta Networks (GDN) \citep{yang2025gated}. Purely recurrent models still lag attention on exact associative recall, prompting hybrid designs that interleave linear recurrences with sliding-window or global attention, including Griffin \citep{de2024griffin}, Zamba \citep{glorioso2024zamba}, Hymba \citep{dong2024hymba}, and recent production hybrid models \citep{qwen2025qwen3,qwen2026omni}. Compressive Transformers \citep{rae2020compressive} likewise compress past activations into coarse memory slots, while \citet{kasai2021finetuning} demonstrated that pretrained attention weights can be transferred into recurrent architectures without training from scratch. However, existing hybrid models execute a single symmetric pass over every token. \ATSA{} reorganizes hybrid primitives into an asymmetric two-sweep graph where the recurrent encoder reads the sequence once and a shared attention library refines only target tokens.

\paragraph{Recurrent Depth, Looped Models, and Latent Computation.}
Decoupling computation depth from parameter count dates back to Adaptive Computation Time \citep{graves2016adaptive} and Universal Transformers \citep{dehghani2019universal}. Recent work scales continuous latent reasoning via hidden-state feedback \citep[Coconut;][]{hao2024coconut} and recurrent-depth blocks \citep[Huginn;][]{geiping2025scaling}. Most closely related are contemporary analyses of looped architectures: \citet{zaznov2026causal} augment looped Transformers with gated prefix-specific latent workspaces at sub-$110\text{M}$ scale, while \citet{huang2026looped} systematically benchmark looped topology, input injection, and recurrent-state design from scratch. \ATSA{} differs in three respects: (i) Pass~1 and Pass~2 are explicitly asymmetric rather than homogeneous loops; (ii) Pass~2 runs exclusively on supervised or decoding target positions rather than re-processing full contexts; and (iii) rather than duplicating activations across parallel shared-weight workspaces (which we prove collapses), \ATSA{} separates episode-level state in an explicit FP32 prefix memory and injects sparse routed parameters exclusively in Pass~2.

\paragraph{Sparse Upcycling, Looped MoE, and Auxiliary-Loss-Free Routing.}
Mixture-of-Experts models \citep{fedus2022switch} expand conditional capacity at near-constant active FLOPs, and Sparse Upcycling \citep{komatsuzaki2023sparse} initializes MoE layers from dense checkpoints. To prevent routing collapse without distorting task gradients through auxiliary load-balancing penalties, \citet{wang2024auxiliary} and \citet{deepseek2024v3} update per-expert routing biases outside backpropagation. Very recently, concurrent work has begun combining weight-reusing loops with sparse experts in homogeneous Looped MoE architectures \citep{zhu2026mixture,tian2026looptitan,zeng2026scaling}, where iterating sparse blocks on every pass introduces severe expert-weight memory bandwidth overhead \citep{xiao2026loopseer}. By contrast, \ATSA{} restricts auxiliary-loss-free sparse MoE exclusively to the target-selective second sweep---imposing zero expert FLOPs or bandwidth cost on Pass~1 sequence reading---and zero-initializes expert output projections so sparse upcycling begins at exact functional equivalence to the dense parent.

\paragraph{Interpretability of Latent and Recurrent Reasoning.}
Inspecting intermediate model states began with vocabulary projections such as the Tuned Lens \citep{belrose2023tuned} and Patchscopes \citep{ghandeharioun2024patchscopes}. For latent reasoning models, \citet{dilgren2026latent} examine when hidden reasoning tokens are causally required and decodable. Most recently, \citet{ostrow2026mathematical} formalized Anthropic's Jacobian Lens (J-lens) as extracting leading finite-time Lyapunov modes of hidden representations. Applying J-lens to looped Transformers, \citet{wang2026looped} discovered that looped models require per-iteration lenses and that homogeneous recurrence in Ouro overwrites its state every loop, reducing causal edit survival from $56.1\%$--$74.4\%$ in standard Transformers to $18.7\%$. Extending J-lens to Mamba, \citet{wang2026mamba} introduced sign-guarded steering and demonstrated that joint recurrent-state and residual readouts outperform residual-only lenses. Our Two-Sweep Jacobian Lens directly builds on these tools to test whether \ATSA{}'s explicit additive prefix memory preserves cross-sweep causal state better than overwritten homogeneous loops.

\paragraph{Exact Long-Context Memory Systems and Multimodal Cross-Attention.}
Training over $256\text{K}$ contexts on commodity GPUs builds on exact IO-aware online-softmax attention \citep{milakov2018online,dao2022flashattention,dao2024flashattention2}, activation checkpointing \citep{chen2016training}, parallel prefix scans \citep{blelloch1990prefix}, and block-wise $8$-bit optimization \citep{dettmers2022optimizers}. For multimodal extensions, decoupling compact token-stream anchors from out-of-band perceptual banks follows cross-attention bottleneck designs such as Perceiver \citep{jaegle2021perceiver} and BLIP-2 \citep{li2023blip2}, specialized here into dual $3$D-RoPE readers aligned with Pass~1 gist extraction and Pass~2 memory-conditioned foveated retrieval.

\FloatBarrier
\section{Method: Asymmetric Two-Sweep Architecture (\ATSA{})}
\label{sec:method}

\begin{figure}[!tbp]
    \centering
    \includegraphics[width=\textwidth]{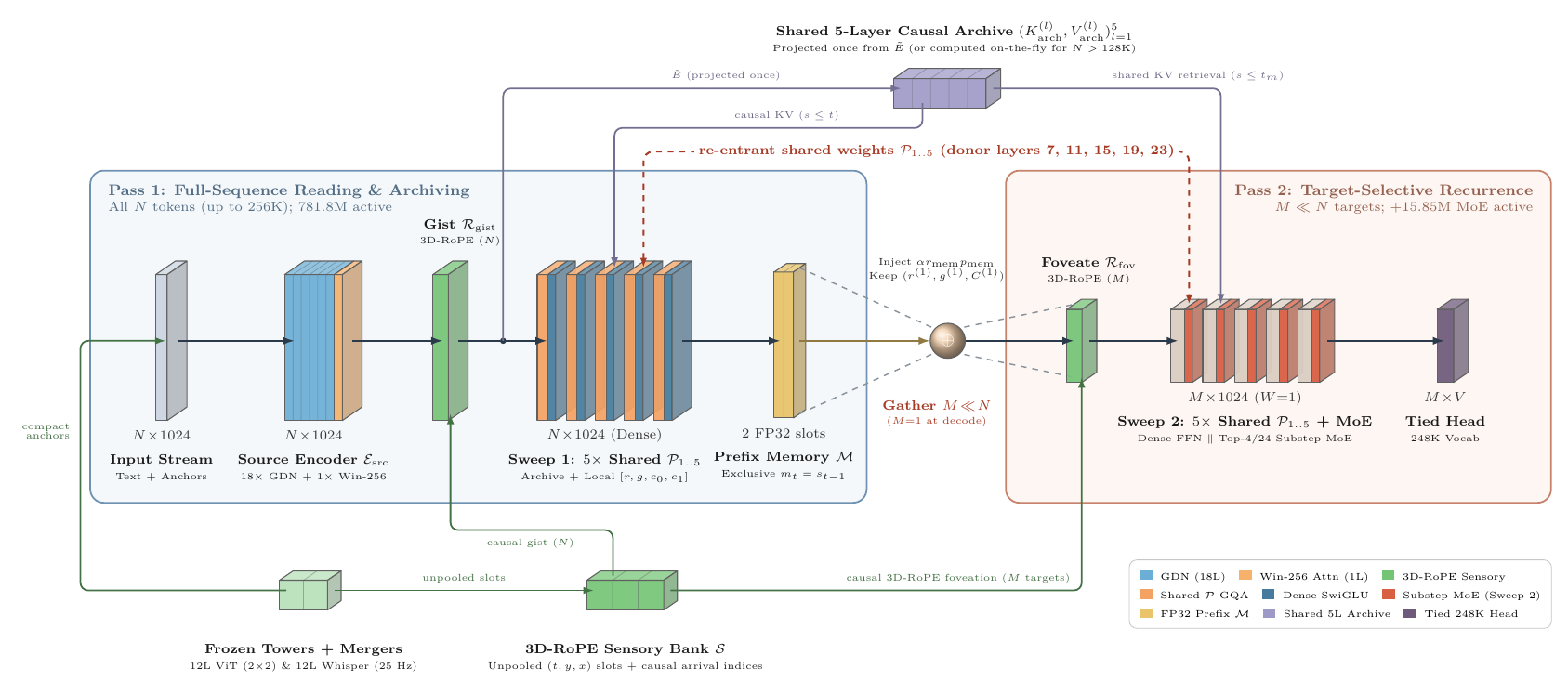}
    \caption{\textbf{Asymmetric Two-Sweep Architecture (\ATSA{}).} \emph{Pass~1 (left)} encodes all $N$ input tokens once through a linear-time Source Encoder $\SourceEnc$, projects a single shared causal KV archive, runs dense Sweep~1 through $L_{\mathrm{proc}}$ shared Procedure blocks $\ProcLib$, and accumulates an exclusive $K_{\mathrm{slot}}$-slot FP32 Prefix Memory $\MemCell$. \emph{Pass~2 (right)} gathers only the $M \ll N$ target indices ($M{=}1$ at decode), injects $\MemCell$ additively, and re-executes the \emph{same} Procedure weights $\ProcLib$ alongside a Pass-2-only sparse SwiGLU MoE bank $\SubstepMoE$ (with optional dual $3$D-RoPE sensory readers $\ReaderGist, \ReaderFov$ for multimodal inputs).}
    \label{fig:architecture}
\end{figure}

Let $\mathbf{x} = (x_1, \dots, x_N)$ denote an input sequence (or packed batch of episodes) of total length $N$, and let $\mathcal{I} = \{t_1, \dots, t_M\} \subseteq \{1, \dots, N\}$ denote the $M \ll N$ supervised target positions during training, or the single active frontier index $t_1 = N$ during autoregressive decoding. Figure~\ref{fig:architecture} illustrates the resulting asymmetric computation graph.

\subsection{Backbone-Agnostic Partitioning and Shared Causal Archive}
\label{sec:method_partition}

\ATSA{} organizes an $L$-layer hybrid sequence backbone---combining linear-time recurrent layers (here Gated Delta Networks \citep{yang2025gated} plus an optional short-window local attention layer) and $L_{\mathrm{proc}}$ full grouped-query attention (GQA) blocks with partial Rotary Position Embeddings \citep{su2024roformer}---into two distinct functional modules:
\begin{itemize}[leftmargin=1.4em,itemsep=2pt,topsep=2pt]
    \item \textbf{Linear-Time Source Encoder ($\SourceEnc$, $L_{\mathrm{src}}$ layers):} Contains all recurrent layers (and a single bounded sliding-window attention layer in the local stem). Every layer in $\SourceEnc$ executes in $O(N)$ time with $O(1)$ per-step recurrent or ring-buffer state, mapping embeddings to a contextual evidence stream $E = \SourceEnc(\mathbf{x}) \in \mathbb{R}^{N \times d}$. (When optional multimodal inputs are present, a causal gist reader updates $\tilde{E} = E + \ReaderGist(E, \SensoryBank)$; for text-only models, $\tilde{E} = E$.)
    \item \textbf{Shared Re-entrant Procedure Library ($\ProcLib_{1..L_{\mathrm{proc}}}$):} The $L_{\mathrm{proc}}$ full GQA+SwiGLU blocks act as a reusable computation library invoked once densely across all $N$ tokens in Sweep~1 and a second time selectively over the $M$ target positions in Sweep~2.
\end{itemize}

Because $\SourceEnc$ and $\ProcLib$ use standard hybrid block interfaces, \ATSA{} can be instantiated at arbitrary width and depth from scratch (e.g., $124\text{M}$ parameters with $L_{\mathrm{src}}{=}9, L_{\mathrm{proc}}{=}3$) or constructed via zero-discard weight-preserving partitioning of a pretrained $3{:}1$ hybrid model (e.g., $L_{\mathrm{src}}{=}19, L_{\mathrm{proc}}{=}5$ at $0.88\text{B}$; full dimension tables in Appendix~\ref{app:instantiations}).

\paragraph{Shared Causal KV Archive.}
For each procedure block $l \in \{1, \dots, L_{\mathrm{proc}}\}$, the evidence stream $\tilde{E}$ defines a single read-only causal key--value archive:
\begin{equation}
    \bigl(K_{\mathrm{arch}}^{(l)}, V_{\mathrm{arch}}^{(l)}\bigr)
    = \operatorname{KVProj}^{(l)}\!\bigl(\operatorname{Norm}_{\mathrm{in}}^{(l)}(\tilde{E}),\, \mathrm{pos}_{1:N}\bigr).
    \label{eq:archive}
\end{equation}
Crucially, this archive is shared between both sweeps: Sweep~1 position $t$ attends causally to keys $s \le t$, and Sweep~2 target $t_m \in \mathcal{I}$ attends causally to the exact same keys $s \le t_m$. Pass~2 therefore incurs \emph{zero} additional KV-cache memory during inference.

\subsection{Pass~1: Dense Sweep~1 and Exclusive FP32 Prefix Memory}
\label{sec:method_pass1}

Sweep~1 initializes a single-root ($W{=}1$) latent state $(r^{(0)}, g^{(0)}, C^{(0)})$ at every token position $t \in \{1,\dots,N\}$ from $\tilde{E}_t$: a goal vector $g_t^{(0)} = \tanh(W_g \RMSNorm(\tilde{E}_t) + \rho_0) \in \mathbb{R}^d$, a workspace residual $r_t^{(0)} = \tilde{E}_t + 0.1\,g_t^{(0)} + \rho_0 \in \mathbb{R}^d$, and a zero-initialized $2$-slot local scratchpad $C_t^{(0)} = \mathbf{0} \in \mathbb{R}^{2 \times d}$, where $\rho_0$ is a learned role vector.

At each substep $l \in \{1,\dots,L_{\mathrm{proc}}\}$, block $\ProcLib_l$ performs dual-path attention over the global causal archive and the position-local $4$-slot bank $B_t^{(l-1)} = [r_t^{(l-1)},\, g_t^{(l-1)},\, C_{t,0}^{(l-1)}+\sigma_0,\, C_{t,1}^{(l-1)}+\sigma_1]$:
\begin{align}
    (q_t^{(l)}, \gamma_t^{(l)}) &= \operatorname{QGateProj}^{(l)}\!\bigl(\operatorname{Norm}_{\mathrm{in}}^{(l)}(r_t^{(l-1)} + 0.1 g_t^{(l-1)}),\, \mathrm{pos}_t\bigr), \\
    a_{\mathrm{arch},t}^{(l)} &= \operatorname{CausalGQA}\!\bigl(q_t^{(l)},\, K_{\mathrm{arch},\le t}^{(l)},\, V_{\mathrm{arch},\le t}^{(l)}\bigr), \\
    a_{\mathrm{loc},t}^{(l)} &= \operatorname{LocalGQA}\!\bigl(q_t^{(l)},\, \operatorname{KVProj}^{(l)}(\operatorname{Norm}_{\mathrm{in}}^{(l)}(B_t^{(l-1)}),\, \mathrm{pos}_t)\bigr), \\
    u_t^{(l)} &= r_t^{(l-1)} + W_O^{(l)}\!\Bigl(\bigl[\mu_t^{(l)} \odot a_{\mathrm{arch},t}^{(l)} + (1-\mu_t^{(l)}) \odot a_{\mathrm{loc},t}^{(l)}\bigr] \odot \sigma(\gamma_t^{(l)})\Bigr),
    \label{eq:substep_attn}
\end{align}
where $\mu_t^{(l)} \in (0,1)^{H_q}$ is a learned per-head mixing gate between archive retrieval and local scratchpad attention, and $\sigma(\gamma_t^{(l)})$ is an output gate. In Sweep~1, the feed-forward update is purely dense,
\begin{equation}
    r_t^{(l)} = u_t^{(l)} + \operatorname{SwiGLU}^{(l)}\!\bigl(\operatorname{Norm}_{\mathrm{post}}^{(l)}(u_t^{(l)})\bigr),
    \label{eq:sweep1_ffn}
\end{equation}
followed by gated updates of $(g_t^{(l)}, C_t^{(l)})$ via a lightweight controller. After $L_{\mathrm{proc}}$ substeps, a gated terminal projection produces Sweep-1 summary roots $r_t^{(1)}$ alongside $(g_t^{(1)}, C_t^{(1)})$.

\paragraph{Exclusive $K_{\mathrm{slot}}$-Slot FP32 Prefix Memory ($\MemCell$).}
To propagate episode-level latent summaries from Sweep~1 into Sweep~2 without leaking current-token or cross-document information, $\MemCell$ ($K_{\mathrm{slot}}{=}2$) derives write gates $\lambda_t \in (0,1)$, payloads $p_t \in (-1,1)^d$, and slot weights $\pi_t \in \Delta^{K_{\mathrm{slot}}}$ from FP32-normalized Sweep-1 roots $\hat{r}_t = \operatorname{Norm}_{\mathrm{FP32}}(r_t^{(1)})$:
\begin{align}
    \lambda_t &= \sigma\!\Bigl(\tfrac{1}{\sqrt{d}}\langle \hat{r}_t, w_{\mathrm{gate}} \rangle + b_{\mathrm{gate}}\Bigr),
    & p_t &= \tanh(W_{\mathrm{mem}} \hat{r}_t), \\
    \pi_{t} &= \Softmax\!\Bigl(\tfrac{1}{\sqrt{d}}\langle \hat{r}_t, \operatorname{Norm}_{\mathrm{FP32}}(S_{\mathrm{code}}) \rangle\Bigr),
    & \beta_{t,k} &= \lambda_t \, \pi_{t,k}.
    \label{eq:mem_writes}
\end{align}
Within each packed episode (resetting strictly when $\mathrm{is\_start}_t = 1$), $\MemCell$ executes a segmented affine prefix scan in \textbf{FP32}:
\begin{equation}
    s_{t,k} = (1 - \beta_{t,k}) \, s_{t-1,k} \, \mathbb{I}[\neg\mathrm{is\_start}_t] + \beta_{t,k} \, p_t,
    \qquad
    m_{t,k} = \begin{cases} \mathbf{0}, & \mathrm{is\_start}_t = 1, \\ s_{t-1,k}, & \text{otherwise}. \end{cases}
    \label{eq:mem_scan}
\end{equation}
The exclusive shift $m_t = s_{t-1}$ guarantees strict causality: position $t$ reads only summaries accumulated from tokens strictly preceding $t$ in the same document. Maintaining Eq.~\eqref{eq:mem_scan} in FP32 is not merely defensive hygiene; low-precision accumulation causes long-horizon exponential moving averages to freeze completely:

\begin{proposition}[IEEE-754 \texttt{bfloat16} EMA Stagnation Bound]
\label{prop:stagnation}
Consider a scalar EMA update $s_t = \operatorname{fl}\!\bigl((1-\beta)s_{t-1} + \beta p_t\bigr)$ in IEEE-754 \texttt{bfloat16} (round-to-nearest-even, $7$ explicit mantissa bits, unit roundoff $u = 2^{-8}$). Let $e = \lfloor \log_2 |s_{t-1}| \rfloor$ for a nonzero normal state $s_{t-1}$, so $\ulp(s_{t-1}) = 2^{e-7}$. Whenever
\begin{equation}
    \beta \, |p_t - s_{t-1}| < \tfrac{1}{2}\ulp(s_{t-1}) = 2^{e-8},
    \quad \text{and in particular whenever} \quad
    \beta < \frac{2^{-8}}{1 + |p_t|/|s_{t-1}|},
\end{equation}
the rounded state equals $s_{t-1}$ identically (zero update). For $|p_t| \le |s_{t-1}|$, any write rate $\beta < 2^{-9} \approx 1.95 \times 10^{-3}$ stalls identically in \texttt{bfloat16}, whereas in FP32 ($u = 2^{-24}$) the stagnation floor drops by $2^{16} = 65{,}536\times$ to $\approx 2.98 \times 10^{-8}$.
\end{proposition}

The proof appears in Appendix~\ref{app:proofs}. Executing $\MemCell$'s segmented scan and reverse adjoint in FP32 removes this floor at negligible memory overhead.

\subsection{Pass~2: Target-Selective Refinement, Workspace Collapse, and Substep MoE}
\label{sec:method_pass2}

Pass~2 operates exclusively on the $M$ target indices $\mathcal{I} = \{t_1, \dots, t_M\}$. For each $t_m \in \mathcal{I}$, \ATSA{} gathers $(r_{t_m}^{(1)}, g_{t_m}^{(1)}, C_{t_m}^{(1)})$ and the exclusive prefix bank $m_{t_m} \in \mathbb{R}^{K_{\mathrm{slot}} \times d}$, queries $\MemCell$ with $q_{\mathrm{mem},m} = \operatorname{Norm}_{\mathrm{FP32}}(r_{t_m}^{(1)} + 0.1 g_{t_m}^{(1)})$ to produce payload $p_{\mathrm{mem},m}$ and gate $r_{\mathrm{mem},m} \in (0,1)$, and injects memory additively with fixed scale $\alpha = 0.1$:
\begin{equation}
    \tilde{r}_{m}^{(0)} = r_{t_m}^{(1)} + \alpha \, r_{\mathrm{mem},m} \, p_{\mathrm{mem},m}
    \quad \bigl(+\; \ReaderFov(\cdot, \SensoryBank, t_m)\text{ when multimodal}\bigr).
    \label{eq:mem_inject}
\end{equation}

\paragraph{Why Parallel Shared-Weight Workspaces Collapse.}
A tempting strategy for expanding Pass~2 latent computation is to maintain $W{>}1$ parallel workspace vectors per target token, propagate them through the same shared blocks $\ProcLib$, and aggregate them via convex attention at readout. However, convex pooling of shared-weight branches creates a structural gradient bottleneck:

\begin{proposition}[Convex Aggregation and Collinear Terminal Gradients]
\label{prop:collapse}
Let $h_1, \dots, h_W \in \mathbb{R}^d$ be parallel workspace states produced by the same shared Procedure map $\Phi_\theta$ from perturbed initializations $z_w = z_0 + \delta_w$, pooled via convex weights $\pi \in \Delta^W$, $\bar{h} = \sum_{w=1}^{W} \pi_w h_w$, before a linear head $W_{\mathrm{out}}\bar{h}$ and convex cross-entropy loss $\mathcal{L}(W_{\mathrm{out}}\bar{h})$. Then:
\begin{enumerate}[leftmargin=1.5em,itemsep=1pt,topsep=2pt]
    \item \emph{(Direct gradient collinearity.)} Holding $\pi$ fixed, every workspace receives the exact same gradient direction $g_{\bar{h}} = \nabla_{\bar{h}}\mathcal{L}$ scaled only by its nonnegative weight: $\partial\mathcal{L}/\partial h_w = \pi_w g_{\bar{h}}$ for all $w \in \{1,\dots,W\}$.
    \item \emph{(Jensen bound.)} By convexity, $\mathcal{L}(\sum_w \pi_w h_w) \le \sum_w \pi_w \mathcal{L}(h_w)$, with equality when $h_1 = \dots = h_W$; minimizing over $\pi \in \Delta^W$ alone cannot surpass $\min_w \mathcal{L}(h_w)$ unless branches produce complementary, canceling logit errors---which collinear shared-weight gradients do not incentivize.
\end{enumerate}
\end{proposition}

The proof appears in Appendix~\ref{app:proofs}, and \S\ref{sec:exp_scaled} confirms this collapse empirically ($W{=}3$ cosine similarity $0.99895$). Accordingly, \ATSA{} maintains a single workspace ($W{=}1$) and instead introduces dedicated, conditionally routed parameter capacity exclusively in Sweep~2.

\paragraph{Sweep-2-Only Auxiliary-Loss-Free Substep MoE ($\SubstepMoE$).}
When scaling Pass~2 capacity, each Procedure block $l \in \{1,\dots,L_{\mathrm{proc}}\}$ augments its dense Sweep-2 FFN with a parallel sparse SwiGLU residual branch containing $E$ fine-grained experts (Top-$K$ routing):
\begin{equation}
    \tilde{r}_{m}^{(l)} = \tilde{u}_{m}^{(l)} + \operatorname{SwiGLU}^{(l)}(\hat{u}_m^{(l)}) + \SubstepMoE^{(l)}\bigl(\tilde{u}_m^{(l)},\, \hat{u}_m^{(l)}\bigr),
    \qquad
    \hat{u}_m^{(l)} = \operatorname{Norm}_{\mathrm{post}}^{(l)}(\tilde{u}_m^{(l)}).
    \label{eq:sweep2_moe_resid}
\end{equation}
Routing probabilities $\mathbf{p}_m^{(l)} = \Softmax(W_{\mathrm{router}}^{(l)}\RMSNorm_{\mathrm{FP32}}(\tilde{u}_m^{(l)}) + b_{\mathrm{sub}}^{(l)})$ are evaluated in FP32, and experts are selected using an auxiliary-loss-free load-balancing bias $\mathbf{b}_{\mathrm{bal}}^{(l)}$ \citep{wang2024auxiliary,deepseek2024v3}:
\begin{equation}
    \mathcal{K}_m^{(l)} = \TopK\!\bigl(\sg(\mathbf{p}_m^{(l)}) + \sg(\mathbf{b}_{\mathrm{bal}}^{(l)}),\, K\bigr),
    \qquad
    w_{m,e}^{(l)} = \frac{p_{m,e}^{(l)}}{\sum_{j \in \mathcal{K}_m^{(l)}} p_{m,j}^{(l)}}.
    \label{eq:moe_route}
\end{equation}
After each optimizer step, $\mathbf{b}_{\mathrm{bal}}^{(l)}$ shifts by $\eta_{\mathrm{bal}} \operatorname{sign}(\bar{c} - \mathbf{c}^{(l)})$ (clipped to $[-0.25, 0.25]$), preserving gradient-clean cross-entropy optimization. For sparse upcycling from a dense checkpoint, expert output projections are zero-initialized ($W_{\mathrm{down},e}^{(l)} \equiv \mathbf{0}$) with block-orthogonal $(W_{\mathrm{gate},e}^{(l)}, W_{\mathrm{up},e}^{(l)})$, ensuring exact logit identity at step $0$. Following substep $L_{\mathrm{proc}}$, a learned terminal gate integrates the local scratchpad before final RMSNorm and the tied vocabulary projection.

\subsection{Optional Out-of-Band Multimodal Sensory Bridges}
\label{sec:method_sensory}

In omni-modal instantiations, frozen perceptual encoders (vision and audio) project visual patches and audio frames through compact mergers to inject sparse inline anchors into $\mathbf{x}$, while depositing unpooled spatiotemporal features with causal arrival indices into an out-of-band Sensory Bank $\SensoryBank$. Two lightweight axial $3$D-RoPE cross-attention modules with zero-initialized per-head residual gates align naturally with the two sweeps: $\ReaderGist$ attends causally from all $N$ positions after $\SourceEnc$ for coarse gist extraction, whereas $\ReaderFov$ attends exclusively from the $M$ target positions after $\MemCell$ injection for memory-conditioned foveated re-reading. Exact dimensions are given in Appendix~\ref{app:instantiations}.

\subsection{Exact Long-Context Streaming and Margin-Verified Incremental Decoding}
\label{sec:method_systems}

Although $\SourceEnc$ is linear in $N$ and Pass~2 operates only on $M \ll N$ targets, training at $N{=}256\text{K}$ on a single $16\,\text{GiB}$ GPU still exhausts memory if $O(N)$ intermediates---such as full archive KV caches, unchunked prefix scans, or $M \times V$ logit matrices---are materialized. We eliminate every $O(N)$ memory spike \emph{without} numerical approximation via four exact streaming primitives (full derivations and tile constants in Appendix~\ref{app:exact_streaming} and \ref{app:hyperparams}):
\begin{enumerate}[leftmargin=1.4em,itemsep=1pt,topsep=2pt]
    \item \textbf{Grouped-Checkpoint Linear Source Streaming:} $\SourceEnc$ streams recurrent layers in fixed token chunks under grouped activation checkpointing \citep{chen2016training}, bounding encoder memory independently of $N$.
    \item \textbf{On-the-Fly Key-Tiled Archive Attention:} Above a context threshold ($128\text{K}$ in our $0.88\text{B}$ run), the $5$-layer KV archive is never materialized; key--value tiles are projected on-the-fly from $\tilde{E}$ and merged exactly via online log-sum-exp softmax reduction \citep{milakov2018online,dao2024flashattention2}, with matching tiled recomputation in backward.
    \item \textbf{Boundary-Carry FP32 Prefix Scan and Reverse Adjoint:} $\MemCell$ streams in chunks, saving only scalar boundary carries ($\le 128\,\text{KiB}$ at $256\text{K}$) and replaying an exact reverse segmented affine scan during backpropagation (Appendix~\ref{app:exact_streaming}).
    \item \textbf{Sharded Online-Softmax Cross-Entropy and $8$-Bit Optimization:} Vocabulary logits and exact gradients are fused in row-sharded online-softmax Triton kernels, paired with block-wise $8$-bit AdamW \citep{dettmers2022optimizers}.
\end{enumerate}

\paragraph{Incremental CUDA-Graph Decoding with Adaptive FP32 Margin Verification.}
During autoregressive generation, prefill populates a constant-size recurrent state for $\SourceEnc$, a short ring buffer for the local stem attention, the single shared causal KV archive, and the $2$-slot FP32 state of $\MemCell$. Each decode step ($M{=}1$) runs inside a static CUDA Graph using batched small-token projections for $\SubstepMoE$. Because low-precision incremental attention can occasionally flip greedy $\arg\max$ decisions when the top-$2$ logits are nearly tied, we evaluate output logits in FP32 and trigger exact full-prefix verification only when the top-$2$ margin falls below a threshold:
\begin{equation}
    \text{verify step } t \iff \Delta_t \triangleq z_{(1)} - z_{(2)} < \delta, \qquad \delta = 0.0625.
    \label{eq:margin_verify}
\end{equation}
This bounds verification overhead to low-margin frontier tokens while preventing cumulative autoregressive drift.

\section{Experiments}
\label{sec:experiments}

We organize our empirical evaluation around four scientific questions:
\begin{enumerate}[leftmargin=1.5em,itemsep=1pt,topsep=2pt]
    \item \textbf{RQ1 (Architectural Inductive Bias From Scratch, \S\ref{sec:exp_124m}):} Under strictly matched parameters, corpus, tokenizer, and compute at $124\text{M}$ scale, does \ATSA{} outperform both a modernized Transformer and an identical single-pass hybrid baseline?
    \item \textbf{RQ2 (Scaling, Falsification, MoE Causality, and Post-RL Capability, \S\ref{sec:exp_scaled}):} At $0.88\text{B}$ scale via weight-preserving transfer, does controlled $W{=}1$ vs.\ $W{=}3$ testing confirm Proposition~\ref{prop:collapse}, does Sweep-2-only MoE become causally relied upon, and how does the post-RL model perform on external benchmarks?
    \item \textbf{RQ3 (Latent Interpretability via Two-Sweep Jacobian Lens, \S\ref{sec:exp_jlens}):} Can unwritten intermediate concepts be decoded from \ATSA{}'s Sweep-1 and $\MemCell$ states, and does explicit additive prefix memory improve cross-sweep causal edit survival over homogeneous looped models?
    \item \textbf{RQ4 (Single-GPU Long-Context Systems Envelope, \S\ref{sec:exp_systems}):} Do exact streaming and margin-verified CUDA-Graph decoding sustain zero-offload $256\text{K}$ training and interactive inference within $16\,\text{GiB}$ VRAM?
\end{enumerate}
All runs execute on a single NVIDIA RTX~5070~Ti ($15.51\,\text{GiB}$ usable VRAM). Complete hyperparameters, training schedules, and hardware configurations are documented in Appendix~\ref{app:hyperparams}.

\subsection{RQ1: Controlled From-Scratch Study at \texorpdfstring{$124\text{M}$}{124M} Scale}
\label{sec:exp_124m}

To isolate \ATSA{}'s architectural inductive bias without pretraining confounders, we train three strictly matched $\approx 124.8\text{M}$-parameter language models from scratch on $1.0\text{B}$ tokens drawn from FineWeb-Edu \citep{penedo2024fineweb} using an identical GPT-2 BPE tokenizer \citep{radford2019language} (padded to $V{=}50{,}304$), sequence length ($2{,}048$), global batch size ($262{,}144$ tokens/step), cosine learning-rate schedule, optimizer, and random seed (exact layer widths in Appendix~\ref{app:instantiations}):
\begin{enumerate}[leftmargin=1.4em,itemsep=1pt,topsep=2pt]
    \item \textbf{Modern Transformer-$124\text{M}$:} Pure causal GQA with RoPE, SwiGLU, RMSNorm, and QK-Norm---controlling for modern primitives relative to historical GPT-2.
    \item \textbf{Single-Pass Hybrid-$124\text{M}$:} Identical $3{:}1$ GDN-to-GQA ratio and modern primitives without Sweep~2 or $\MemCell$---isolating the pure causal effect of \ATSA{}'s asymmetric second sweep and prefix memory.
    \item \textbf{\ATSA{}-$124\text{M}$:} Parameter-matched $3{:}1$ hybrid partitioned into Pass~1 ($\SourceEnc$, dense Sweep~1, exclusive FP32 $\MemCell$) and Pass~2 (target-selective Sweep~2).
\end{enumerate}

\begin{figure}[!htbp]
    \centering
    \includegraphics[width=\textwidth]{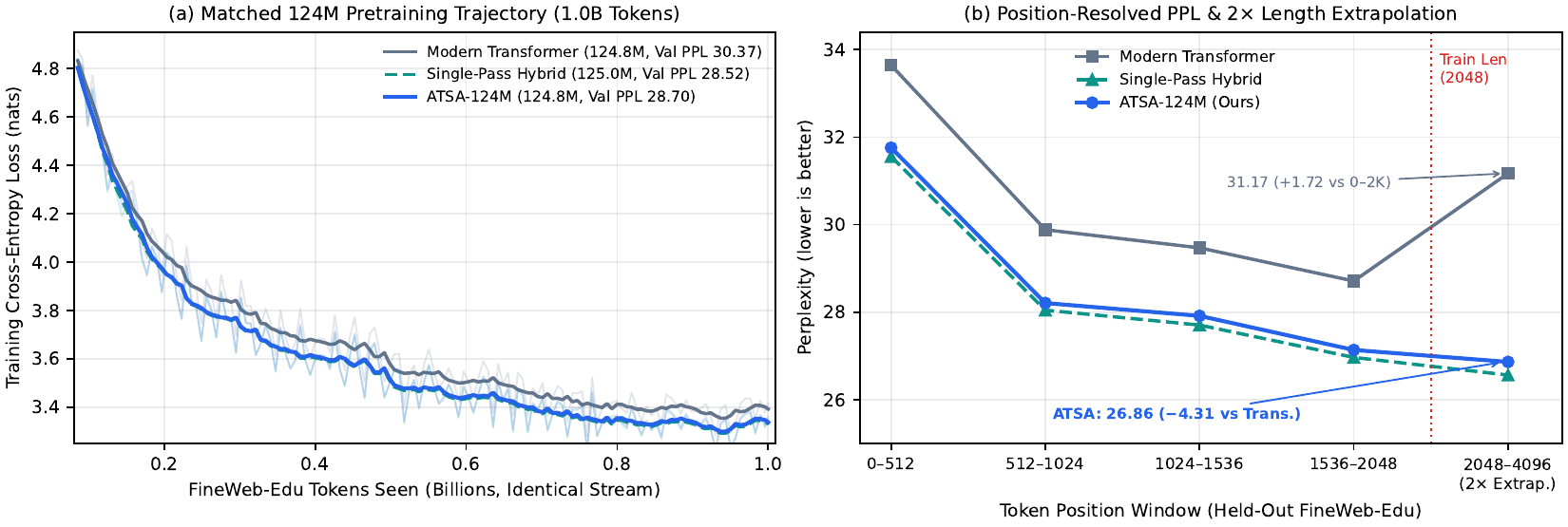}
    \caption{\textbf{Controlled $124\text{M}$ from-scratch pretraining trajectories and length extrapolation.} \emph{(a)} Training cross-entropy across the identical $1.0\text{B}$-token FineWeb-Edu stream ($7$-point moving average over raw $25$-step logs): both $3{:}1$ hybrids separate cleanly below Modern Transformer from $0.15\text{B}$ tokens onward. \emph{(b)} Position-resolved held-out FineWeb-Edu perplexity across $512$-token windows inside the $2{,}048$-token training length and $2\times$ extrapolation ($2{,}048\text{--}4{,}096$): Modern Transformer degrades past $2{,}048$ ($28.71 \to 31.17$), whereas Single-Pass Hybrid ($26.56$) and \ATSA{}-$124\text{M}$ ($26.86$) continue improving monotonically.}
    \label{fig:124m}
\end{figure}

Table~\ref{tab:pretrain124m} and Figure~\ref{fig:124m} present held-out perplexity on $2.10\text{M}$ FineWeb-Edu validation tokens, full WikiText-103 test perplexity ($284.7\text{K}$ tokens), $2\times$ length extrapolation ($2{,}048\text{--}4{,}096$ tokens on $524\text{K}$ held-out tokens beyond the $2{,}048$-token training window), five standard zero-shot benchmarks ($n{=}500$ items each), synthetic state-tracking/multi-hop recall ($n{=}200$), and inference-time causal ablations of \ATSA{}'s Sweep~2 and $\MemCell$.

\begin{table}[!htbp]
\centering
\caption{\textbf{Controlled $124\text{M}$ from-scratch ablation ($1.0\text{B}$ FineWeb-Edu tokens, identical data order, global batch size, and seed).} Held-out perplexity (lower is better) covers $2.10\text{M}$ FineWeb-Edu validation tokens (\emph{FW-Edu}), full WikiText-103 test (\emph{WT-103}), and $2\times$ length extrapolation beyond the $2{,}048$-token training window (\emph{4K Extr.}, tokens $2{,}048\text{--}4{,}096$). Zero-shot accuracy ($\%$, higher is better) uses exact log-likelihood scoring ($n{=}500$ per benchmark; $n{=}200$ for $4$-way synthetic \emph{State/Hop}, chance $25\%$). Bottom rows report inference-time causal ablations of the trained \ATSA{}-$124\text{M}$ checkpoint without retraining.}
\label{tab:pretrain124m}
\scriptsize
\setlength{\tabcolsep}{3.6pt}
\renewcommand{\arraystretch}{1.14}
\resizebox{\textwidth}{!}{%
\begin{tabular}{lccccccccc}
\toprule
\textbf{Model (Params)} & \textbf{FW-Edu$\downarrow$} & \textbf{WT-103$\downarrow$} & \textbf{4K Extr.$\downarrow$} & \textbf{HellaSwag$\uparrow$} & \textbf{PIQA$\uparrow$} & \textbf{ARC-E$\uparrow$} & \textbf{WinoG$\uparrow$} & \textbf{LAMBADA$\uparrow$} & \textbf{State/Hop$\uparrow$} \\
\midrule
Modern Transformer ($124.77\text{M}$) & $30.37$ & $49.83$ & $31.17$ & $37.2\%$ & $\mathbf{61.0\%}$ & $41.8\%$ & $\mathbf{53.4\%}$ & $14.8\%$ & $18.0\%$ \\
Single-Pass Hybrid ($125.02\text{M}$) & $\mathbf{28.52}$ & $\mathbf{46.65}$ & $\mathbf{26.56}$ & $\mathbf{38.6\%}$ & $60.4\%$ & $42.6\%$ & $48.0\%$ & $15.6\%$ & $\mathbf{26.0\%}$ \\
\textbf{\ATSA{}-$124\text{M}$} ($124.76\text{M}$) & $28.70$ & $47.09$ & $26.86$ & $37.4\%$ & $59.2\%$ & $\mathbf{42.8\%}$ & $49.4\%$ & $\mathbf{17.2\%}$ & $24.0\%$ \\
\midrule
\quad -- w/o $\MemCell$ ($\alpha{=}0$) & $28.72$ & --- & --- & --- & --- & --- & --- & --- & --- \\
\quad -- w/o Sweep~2 (Sweep~1 only) & $38.32$ & --- & --- & --- & --- & --- & --- & --- & --- \\
\bottomrule
\end{tabular}%
}
\end{table}

Three calibrated findings emerge from the $124\text{M}$ study:
\begin{enumerate}[leftmargin=1.5em,itemsep=2pt,topsep=2pt]
    \item \textbf{Substantial perplexity, extrapolation, and long-range gains over Modern Transformer:} With identical parameter budget ($124.76\text{M}$ vs.\ $124.77\text{M}$), \ATSA{}-$124\text{M}$ outperforms Modern Transformer across every language-modeling metric: $-1.67$ FineWeb-Edu PPL ($28.70$ vs.\ $30.37$, $-5.5\%$), $-2.74$ WikiText-103 PPL ($47.09$ vs.\ $49.83$, $-5.5\%$), and $-4.31$ PPL on $2\times$ length extrapolation ($26.86$ vs.\ $31.17$, where Modern Transformer degrades by $+1.72$ PPL relative to its $0\text{--}2\text{K}$ window while \ATSA{} improves by $-0.97$ PPL). On downstream probes, \ATSA{} leads both baselines on long-range final-word prediction (LAMBADA $17.2\%$ vs.\ $14.8\%$ Transformer / $15.6\%$ Hybrid) and ARC-Easy ($42.8\%$), and improves $+6.0$ pp over Transformer on synthetic State/Hop (though all three base models remain near $25\%$ $4$-way chance after $1.0\text{B}$ tokens of pure web pretraining).
    \item \textbf{Tight parameter-matched parity with Single-Pass Hybrid and honest dense-pretraining overhead:} Relative to the exact $3{:}1$ Single-Pass Hybrid control (which holds $+260\text{K}$ more parameters and $5.3\%$ wider FFNs, $1{,}920$ vs.\ $1{,}824$, because \ATSA{} budgets its controller and $\MemCell$ inside the strict $124.8\text{M}$ cap), \ATSA{}-$124\text{M}$ matches held-out perplexity within $+0.19$ FineWeb PPL ($+0.0065$ nats), $+0.44$ WikiText-103 PPL, and $+0.30$ extrapolation PPL, while edging out Hybrid on LAMBADA ($+1.6$ pp), WinoGrande ($+1.4$ pp), and ARC-Easy ($+0.2$ pp); five-task zero-shot averages are statistically indistinguishable across all three models ($41.20\%$ \ATSA{}, $41.04\%$ Hybrid, $41.64\%$ Transformer; binomial $\text{SE} \approx 2.2$ pp at $n{=}500$). Crucially, during dense pretraining where every token is a target ($M{=}N$), executing Sweep~2 on all tokens reduces training throughput by $1.50\times$ ($54.6\text{K}$ vs.\ $81.7\text{K}$ tok/s for Hybrid and $84.5\text{K}$ for Transformer at $0\,\text{B}$ swap), confirming that \ATSA{}'s compute advantage targets asymmetric regimes ($M \ll N$ in long-context SFT/RL and autoregressive decoding) rather than dense $M{=}N$ pretraining.
    \item \textbf{Strong Sweep-2 causal reliance vs.\ bounded fixed-$\alpha$ memory amplitude:} Bypassing Sweep~2 at inference degrades \ATSA{}-$124\text{M}$ FineWeb-Edu PPL from $28.70$ to $38.32$ ($+9.62$ PPL, $+0.289$ nats), confirming genuine iterative refinement across the shared procedure weights $\ProcLib_{1..3}$. By contrast, zeroing $\MemCell$ ($\alpha{=}0$) degrades PPL by only $+0.020$ ($28.70 \to 28.72$). Direct activation inspection explains why: although $\MemCell$ writes and reads actively (mean write gate $\bar{\beta}{=}0.307$, read gate $\bar{r}_{\mathrm{mem}}{=}0.626$), the fixed scalar $\alpha{=}0.1$ multiplying a $\tanh$-bounded payload limits the injected vector to just $1.89\%$ of the Sweep-1 residual norm---a mechanistic prediction we verify directly via Two-Sweep Jacobian Lens in \S\ref{sec:exp_jlens}.
\end{enumerate}

\FloatBarrier
\subsection{RQ2: Scaled \texorpdfstring{$0.88\text{B}$}{0.88B} Transfer, Workspace Falsification, MoE Causality, and Post-RL Evaluation}
\label{sec:exp_scaled}

To test \ATSA{} at larger scale under single-GPU compute constraints, we instantiate a $0.88\text{B}$-parameter model ($781.83\text{M}$ dense core + $94.50\text{M}$ Sweep-2 MoE) via weight-preserving transfer from a pretrained $24$-layer $3{:}1$ hybrid checkpoint \citep{qwen2026omni}, partitioning all $18$ GDN layers plus local stem attention into $\SourceEnc$ ($19$ layers) and the remaining $5$ global GQA blocks into $\ProcLib_{1..5}$ (following the warm-start transfer precedent of \citet{kasai2021finetuning}; full multimodal alignment and long-context warm-up schedules appear in Appendix~\ref{app:hyperparams}). Throughout supervised fine-tuning and upcycling, explicit chain-of-thought tags are stripped from target responses as an intentional experimental control to study latent recurrence directly.

\paragraph{Controlled Negative Result: Multi-Workspace Collapse ($W{=}1$ vs.\ $W{=}3$).}
Before adding Sweep-2 MoE, we tested whether expanding Sweep~2 from $W{=}1$ to $W{=}3$ parallel workspaces sharing $\ProcLib_{1..5}$ improves modeling or math/code accuracy. Both branches initialized from the same dense checkpoint and consumed the exact same packed stream ($8.61\text{M}$ input tokens, $4.20\text{M}$ target tokens over $1{,}000$ steps), evaluated on $266{,}621$ held-out target tokens and a $200$-task scratchpad-free greedy math/code suite ($100$ math, $100$ code). We also evaluated disabling the two child branches of $W{=}3$ at inference time without retraining.

\begin{table}[!tbp]
\centering
\caption{\textbf{Controlled $1{,}000$-step workspace ablation ($W{=}1$ vs.\ $W{=}3$, identical token budgets).} Evaluated on $266{,}621$ held-out target tokens and a $200$-task greedy math/code suite (uncached full-prefix decode). Paired exact two-sided $p$-values compare Pass@1 against $W{=}1$ (and $W{=}3$ full vs.\ children disabled).}
\label{tab:workspace}
\footnotesize
\setlength{\tabcolsep}{4.5pt}
\renewcommand{\arraystretch}{1.14}
\resizebox{\textwidth}{!}{%
\begin{tabular}{lccccccc}
\toprule
\textbf{Variant} & \textbf{Train Time} & \textbf{In tok/s} & \textbf{Dev Loss} & \textbf{Dev Acc} & \textbf{WS Cos} & \textbf{Pass@1 (M/C)} & \textbf{Paired $p$} \\
\midrule
$W{=}1$ (Single Root) & $2{,}021.0\,\text{s}$ & $4{,}263$ & $1.42899$ & $68.79\%$ & --- & $11/200$ ($4$/$7$) & --- \\
$W{=}3$ (Shared $\ProcLib_{1..5}$) & $2{,}554.8\,\text{s}$ & $3{,}372$ & $1.42895$ & $68.76\%$ & $0.99895$ & $12/200$ ($3$/$9$) & $1.00$ ($3$ vs.\ $2$) \\
$W{=}3$ (Children Off) & --- & --- & $1.42845$ & $68.78\%$ & --- & $11/200$ ($2$/$9$) & $1.00$ ($1$ vs.\ $0$) \\
\bottomrule
\end{tabular}%
}
\end{table}

Table~\ref{tab:workspace} confirms Proposition~\ref{prop:collapse} decisively. Pairwise cosine similarity across the $W{=}3$ workspaces reached $0.99895$ on validation ($0.99876$ on training batches). Training wall time slowed by $26.4\%$ ($2{,}554.8\,\text{s}$ vs.\ $2{,}021.0\,\text{s}$) while validation loss differed by only $-4.95\times 10^{-5}$ nats ($1.42895$ vs.\ $1.42899$) and validation accuracy declined slightly ($68.76\%$ vs.\ $68.79\%$). Turning off both child branches at inference actually \emph{improved} validation loss to $1.42845$ ($-0.00049$ nats), and Pass@1 was statistically indistinguishable ($12/200$ vs.\ $11/200$, paired $p{=}1.00$).

\paragraph{Sweep-2-Only Sparse MoE Upcycling and Causal Intervention.}
Retiring $W{=}3$, we attached the zero-initialized Sweep-2-only $\SubstepMoE$ bank ($E{=}24$, Top-$4$, $d_{\mathrm{exp}}{=}256$, $+94.50\text{M}$ total / $+15.85\text{M}$ Pass-2 active parameters) to the $W{=}1$ dense checkpoint and trained across a three-horizon long-context curriculum ($32\text{K} \to 64\text{K} \to 256\text{K}$, totaling $542.46\text{M}$ input and $228.71\text{M}$ target tokens in $31.26\,\text{h}$; detailed schedules in Appendix~\ref{app:hyperparams}). At the end of each horizon, we executed a strict \texttt{Experts-Off} causal intervention on horizon-matched validation sets ($492.6\text{K}$ / $333.1\text{K}$ / $205.3\text{K}$ target tokens), zeroing $\SubstepMoE$ without altering dense weights and measuring $\Delta\mathcal{L}_{\mathrm{MoE}} = \mathcal{L}_{\mathrm{full}} - \mathcal{L}_{\mathrm{off}}$ (negative values indicate experts strictly reduce loss).

\begin{table}[!htbp]
\centering
\caption{\textbf{Staged long-context sparse upcycling ($32\text{K} \to 64\text{K} \to 256\text{K}$) and causal \texttt{Experts-Off} interventions.} Each row evaluates held-out cross-entropy on its horizon-matched validation set; $\Delta\mathcal{L}_{\mathrm{MoE}} = \mathcal{L}_{\mathrm{full}} - \mathcal{L}_{\mathrm{off}}$ (negative = active experts help). Note that context horizon covaries with cumulative training tokens, and the $256\text{K}$ stage ran $24.9\%$ of one epoch.}
\label{tab:stage2c}
\scriptsize
\setlength{\tabcolsep}{4.0pt}
\renewcommand{\arraystretch}{1.14}
\resizebox{\textwidth}{!}{%
\begin{tabular}{lcccccccc}
\toprule
\textbf{Horizon} & \textbf{Steps (Ep.)} & \textbf{In/Tgt (M)} & \textbf{Init $\to$ Final} & \textbf{Off} & \textbf{$\Delta\mathcal{L}_{\mathrm{MoE}}$} & \textbf{$\|W_{\mathrm{down}}\|_F$} & \textbf{$H_{\mathrm{norm}}$ Med [IQR]} & \textbf{Pass@1 (M/C)} \\
\midrule
$32\text{K}$ & $16{,}731$ ($100\%$) & $268.9$/$136.1$ & $1.5570 \to 1.5099$ & $1.5095$ & $+0.00034$ & $0.00 \to 23.78$ & $0.961$ $[0.940, 0.970]$ & $11/200$ ($4$/$7$) \\
$64\text{K}$ & $11{,}000$ ($100\%$) & $199.5$/$72.9$ & $1.4335 \to 1.4012$ & $1.4037$ & $-0.00257$ & $23.78 \to 25.45$ & $0.935$ $[0.902, 0.951]$ & $14/200$ ($6$/$8$) \\
$256\text{K}$ & $1{,}200$ ($24.9\%$) & $74.1$/$19.7$ & $1.3078 \to 1.2690$ & $1.2796$ & $\mathbf{-0.01059}$ & $25.45 \to 25.57$ & $0.938$ $[0.904, 0.954]$ & $15/200$ ($7$/$8$) \\
\bottomrule
\end{tabular}%
}
\end{table}

\begin{figure}[!htbp]
    \centering
    \includegraphics[width=\textwidth]{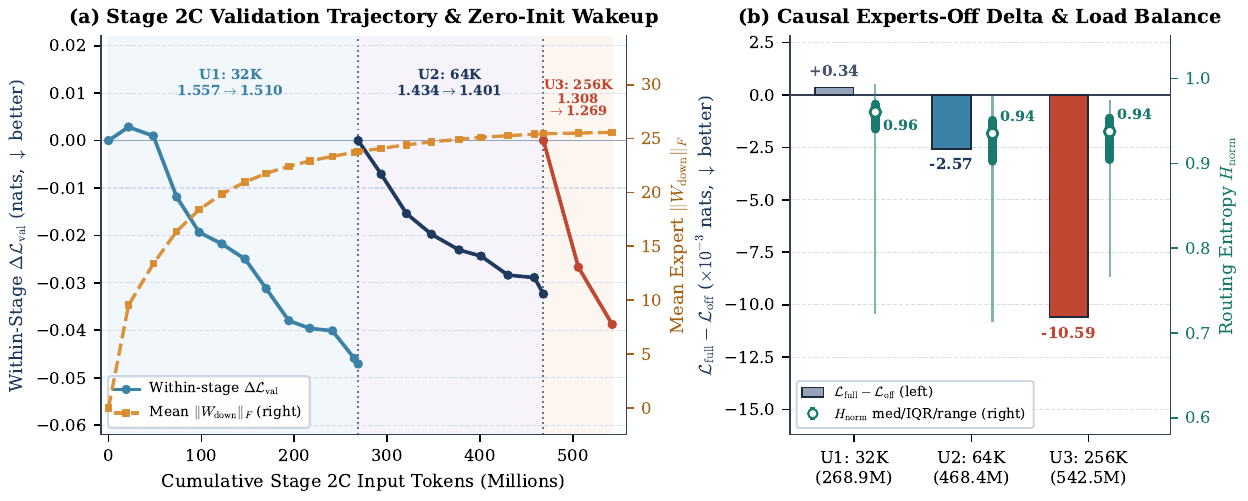}
    \caption{\textbf{Sweep-2 sparse upcycling trajectories and causal \texttt{Experts-Off} impact.} \emph{(a)} Within-horizon validation loss change $\Delta\mathcal{L}_{\mathrm{val}}(t) = \mathcal{L}_{\mathrm{val}}(t) - \mathcal{L}_{\mathrm{val}}(0)$ alongside mean expert output projection Frobenius norm $\|W_{\mathrm{down}}\|_F$. \emph{(b)} End-of-stage causal intervention $\mathcal{L}_{\mathrm{full}} - \mathcal{L}_{\mathrm{off}}$ (left axis, $\times 10^{-3}$ nats) paired with step-level normalized routing entropy $H_{\mathrm{norm}}$ (right axis: median, IQR, min--max).}
    \label{fig:upcycling}
\end{figure}

Table~\ref{tab:stage2c} and Figure~\ref{fig:upcycling} reveal three clear patterns. First, zero-initialized sparse upcycling awoke smoothly without loss spikes across all three horizons ($-0.0471$, $-0.0324$, and $-0.0388$ nats relative to horizon start) as mean $\|W_{\mathrm{down}}\|_F$ grew monotonically from $0.00$ to $25.57$. Second, causal reliance on $\SubstepMoE$ strengthened progressively: after the $32\text{K}$ pass, disabling experts left loss virtually unchanged ($\Delta\mathcal{L}_{\mathrm{MoE}} = +0.00034$ nats), whereas disabling experts degraded loss by $0.00257$ nats after $64\text{K}$ and by $0.01059$ nats ($-0.15$ pp token accuracy) after $256\text{K}$. Because context horizon covaries with cumulative upcycling tokens ($268.9\text{M} \to 542.5\text{M}$), this result proves emerging causal utility over the curriculum rather than isolating horizon length from optimization duration. Third, auxiliary-loss-free bias updates preserved high aggregate routing entropy (median $H_{\mathrm{norm}} \in [0.935, 0.961]$), although sparse target micro-batches still left at least one expert unused on $484/874$, $424/555$, and $31/71$ logged steps, showing that balance holds in aggregate rather than per micro-batch. Pre-RL scratchpad-free greedy Pass@1 rose modestly from $11/200$ to $15/200$.

\paragraph{Post-RL Verifiable, Contamination-Free, and OOD Agentic Evaluation.}
Following sparse upcycling, we apply two retention-safe reinforcement learning stages to the $0.88\text{B}$ \ATSA{} model (hyperparameters and replay recipes in Appendix~\ref{app:hyperparams}): (i) single-turn verifiable-reward RL (\textbf{Post-RLVR}) spanning competition mathematics, Python unit tests, Lean~4 formal proofs, and visual chart/grounding tasks; and (ii) multi-turn sandboxed tool-use RL (\textbf{Post-Agentic RL}) pairing protocol-randomized Python/search environments with pure verified outcome rewards and clean-math supervised replay. To audit generalization without benchmark leakage, we evaluate all three $0.88\text{B}$ checkpoints---Post-Upcycling (Pre-RL), Post-RLVR, and Post-Agentic RL---under identical deterministic verifiers across three pillars: held-out verifiable single-turn ($n{=}500$) and multi-turn sandboxed agentic ($n{=}302$) suites, six post-cutoff contamination-free external benchmarks ($n{=}913$ total, including 2026 math competitions, symbolic perturbations, dynamic reasoning, code, Lean~4, and vision-indispensable reasoning), unseen out-of-distribution (OOD) protocol $\times$ OS $\times$ tool-alias agentic harnesses ($n{=}95$), and an $8\text{K}/32\text{K}$ noisy multi-hop register state-tracking probe of $\MemCell$.

\begin{table}[!htbp]
\centering
\caption{\textbf{Scaled $0.88\text{B}$ \ATSA{} progression across verifiable, post-cutoff contamination-free, OOD agentic, and long-horizon memory suites.} All checkpoints operate strictly without explicit chain-of-thought ($0.0\%$ \texttt{<think>} leakage across all evaluations). \emph{Panel (a)}: Held-out single-turn ($n{=}500$) and multi-turn sandboxed agentic ($n{=}302$, pure verified Pass@1) accuracy, plus zero-shot transfer across unseen agentic harnesses ($n{=}95$: ID JSON/Linux vs.\ unseen XML/PowerShell and fenced-directive/aliased-tool Linux). \emph{Panel (b)}: Six post-cutoff external benchmarks ($n{=}913$) and $8\text{K}/32\text{K}$ $\MemCell$ teacher-forced NLL (full vs.\ \texttt{bypass\_memory}; exact multi-digit match is $0.0\%$ across all stages). $^\dagger$Single-turn BBox IoU ($0.0\% \to 22.2\%$) reflects prior-box mode collapse rather than genuine localization (see text); non-BBox single-turn Pass@1 ($n{=}455$) rises from $6.6\%$ to $12.5\%$ (Post-RLVR) and $11.0\%$ (Post-Agentic RL).}
\label{tab:postrl}
\scriptsize
\setlength{\tabcolsep}{4.2pt}
\renewcommand{\arraystretch}{1.16}
\resizebox{\textwidth}{!}{%
\begin{tabular}{lccccccc}
\toprule
\multicolumn{8}{l}{\textbf{(a) Held-Out Verifiable Single-Turn ($n{=}500$), Multi-Turn Agentic ($n{=}302$), and Unseen OOD Harnesses ($n{=}95$)}} \\
\midrule
\textbf{Checkpoint} & \textbf{Single (No-BBox)} & \textbf{Math/Code/Lean4} & \textbf{Chart/BBox$^\dagger$} & \textbf{Agentic} & \textbf{ID JSON} & \textbf{OOD XML/Fenced} & \textbf{OOD Ret.} \\
\midrule
Pre-RL (Upcycled) & $6.0\%$ ($6.6\%$) & $3.0$/$12.7$/$1.4\%$ & $11.6$/$0.0\%$ & $0.0\%$ & $0.0\%$ & $0.0$/$0.0\%$ & --- \\
Post-RLVR & $\mathbf{13.4\%}$ ($\mathbf{12.5\%}$) & $\mathbf{5.1}$/$\mathbf{18.3}$/$\mathbf{20.8\%}$ & $\mathbf{14.0}$/$22.2\%^\dagger$ & $0.0\%$ & --- & --- & --- \\
Post-Agentic RL & $12.0\%$ ($11.0\%$) & $4.5$/$14.8$/$19.4\%$ & $\mathbf{14.0}$/$22.2\%^\dagger$ & $\mathbf{8.9\%}$ & $\mathbf{6.3\%}$ & $\mathbf{5.3}$/$\mathbf{4.2\%}$ & $\mathbf{75.0\%}$ \\
\midrule
\multicolumn{8}{l}{\textbf{(b) Post-Cutoff Contamination-Free External Suites ($n{=}913$) and Long-Horizon $\MemCell$ Probe ($8\text{K} / 32\text{K}$)}} \\
\midrule
\textbf{Checkpoint} & \textbf{MathArena'26} & \textbf{GSM-Sym (Main)} & \textbf{LiveBench} & \textbf{LCB/Verina} & \textbf{Vision} & \textbf{$\MemCell$ 8K (Byp.)} & \textbf{$\MemCell$ 32K (Byp.)} \\
\midrule
Pre-RL (Upcycled) & $0.0\%$ & $0.0\%$ ($0.0\%$) & $\mathbf{2.3\%}$ & $0.0$/$0.0\%$ & $\mathbf{19.3\%}$ & $2.114$ ($2.117$) & $1.855$ ($1.864$) \\
Post-RLVR & $\mathbf{0.9\%}$ & $0.0\%$ ($0.0\%$) & $1.0\%$ & $0.0$/$0.0\%$ & $17.3\%$ & $2.057$ ($2.073$) & $1.976$ ($1.984$) \\
Post-Agentic RL & $\mathbf{0.9\%}$ & $\mathbf{4.7\%}$ ($\mathbf{12.0\%}$) & $1.3\%$ & $0.0$/$0.0\%$ & $16.7\%$ & $\mathbf{1.817}$ ($1.821$) & $\mathbf{1.795}$ ($1.795$) \\
\bottomrule
\end{tabular}%
}
\end{table}

Table~\ref{tab:postrl} yields four calibrated empirical findings, including clear failure modes and trade-offs:
\begin{enumerate}[leftmargin=1.5em,itemsep=2pt,topsep=2pt]
    \item \textbf{Substantial verifiable reasoning gains under zero scratchpad leakage:} Single-turn verifiable Pass@1 more than doubles from $6.0\%$ pre-RL to $13.4\%$ post-RLVR, driven primarily by formal Lean~4 proofs ($1.4\% \to 20.8\%$), Python unit tests ($12.7\% \to 18.3\%$), and mathematics ($3.0\% \to 5.1\%$). Crucially, qualitative inspection uncovers a reward-shortcut failure on visual grounding: BBox IoU rises nominally from $0.0\%$ to $22.2\%$ solely because the policy collapses onto a high-frequency prior box (\texttt{[0.4, 0.4, 1.0, 1.0]}). Excluding BBox, verified non-shortcut accuracy ($n{=}455$) still nearly doubles ($6.6\% \to 12.5\%$ post-RLVR; $11.0\%$ post-Agentic RL), with $0.0\%$ explicit \texttt{<think>} leakage throughout.
    \item \textbf{Emergence of multi-turn tool use and unseen OOD harness transfer:} Pre-RL and Post-RLVR checkpoints score $0.0\%$ on multi-turn sandboxed execution. After multi-turn agentic RL with early annealing of format-shaping rewards to pure verified outcomes, Pass@1 rises to $8.9\%$ ($27/302$: algorithmic coding $11.5\%$, bugfix repair $16.1\%$, competition math $3.1\%$, scientific coding $0.0\%$; $9.6\%$ under batched export validation), executing an average of $2.29$ sandbox Python calls per episode over $3.99$ turns while retaining $12.0\%$ single-turn accuracy. Crucially, on unseen protocol $\times$ OS $\times$ tool-alias environments ($n{=}95$), accuracy transfers from $6.3\%$ (ID JSON/Linux) to $5.3\%$ (unseen XML/PowerShell) and $4.2\%$ (unseen fenced-directive/aliased-tool Linux), achieving $75.0\%$ OOD retention. By contrast, keeping persistent $+0.15$ protocol-formatting shaping active mid-run caused competition-math accuracy to regress from $3.1\%$ to $0.0\%$ and degraded protocol compliance, confirming that early transition to pure verified rewards is essential for genuine tool-use generalization.
    \item \textbf{Post-cutoff external generalization, multimodal trade-offs, and sub-1B ceilings:} On contamination-free 2026 suites, multi-turn agentic RL with clean-math replay lifts GSM-Symbolic from $0.0\%$ (both Pre-RL and Post-RLVR) to $4.7\%$ overall ($12.0\%$ on \texttt{main}, dropping to $2.0\%$ on \texttt{p1} and $0.0\%$ on \texttt{p2}, within-template std $17.8\%$), while MathArena~2026 rises from $0.0\%$ to $0.9\%$ ($3.0\%$ on HMMT~Feb~2026). Qualitative inspection of Post-RLVR GSM-Symbolic errors shows correct algebraic setup paired with multi-operand mental carry errors, confirming why scratchpad-free sub-$1\text{B}$ models benefit strongly from Python tool offloading and clean-math replay. Conversely, text-dominant RL introduces modest trade-offs on general post-cutoff reasoning (LiveBench $2.3\% \to 1.0\% \to 1.3\%$) and vision-indispensable reasoning (MMStar/MMMU-Pro/CharXiv aggregate $19.3\% \to 17.3\% \to 16.7\%$, though 10-option MMMU-Pro remains at $20.0\%$, $2\times$ chance), while hard post-cutoff code and formal synthesis suites (LiveCodeBench~v5/v6 and Lean~4 Verina~2026) remain at $0.0\%$ across all stages.
    \item \textbf{Long-horizon $\MemCell$ likelihood gains without exact recall saturation:} On the $8\text{K}/32\text{K}$ noisy multi-hop state-tracking probe, exact full-answer match remains $0.0\%$ across all checkpoints, indicating that general SFT/RL does not yet induce exact multi-digit register readout at $32\text{K}$ length. Nevertheless, teacher-forced answer-token NLL improves steadily across RL ($2.114 \to 2.057 \to 1.817$ at $8\text{K}$; $1.855 \to 1.976 \to 1.795$ at $32\text{K}$) and stays lower with $\MemCell$ active than under \texttt{bypass\_memory} across every horizon and stage (reaching $43.8\%$ vs.\ $41.7\%$ token accuracy at $32\text{K}$ post-Agentic RL).
\end{enumerate}

\FloatBarrier
\subsection{RQ3: Probing Latent Recurrence via the Two-Sweep Jacobian Lens}
\label{sec:exp_jlens}

Scratchpad-free latent recurrence trades away human-readable chain-of-thought tokens, raising an urgent mechanistic question: \emph{what intermediate computations actually occur inside Pass~1, $\MemCell$, and Pass~2, and do causal interventions survive across the sweep boundary?}

Building on the mathematical theory of the Jacobian Lens \citep{ostrow2026mathematical} and its recent extensions to looped Transformers \citep{wang2026looped} and Mamba states \citep{wang2026mamba}, we construct a \textbf{Two-Sweep Jacobian Lens} without additional training. For a designated internal state $\mathbf{s} \in \{\tilde{E}, r^{(1,l)}, m_{t,0}, m_{t,1}, p_{\mathrm{mem}}, \tilde{r}^{(2,l)}\}$ at target position $t$, let $h_{\mathrm{final}} = F(\mathbf{s}) \in \mathbb{R}^d$ denote the post-Sweep-2 pre-unembedding representation. Across a calibration set $\mathcal{D}_{\mathrm{cal}}$, we compute the mean Jacobian linear map
\begin{equation}
    \bar{\mathbf{J}}_{s \to h_{\mathrm{final}}} = \frac{1}{|\mathcal{D}_{\mathrm{cal}}|} \sum_{x \in \mathcal{D}_{\mathrm{cal}}} \frac{\partial h_{\mathrm{final}}(x)}{\partial \mathbf{s}(x)},
    \qquad
    \hat{\mathbf{z}}_s(x) = W_{\mathrm{vocab}}\!\bigl(\bar{\mathbf{J}}_{s \to h_{\mathrm{final}}} \, \mathbf{s}(x)\bigr),
    \label{eq:jlens}
\end{equation}
and evaluate two complementary probes on controlled two-hop factual recall, multi-step arithmetic, and variable-binding state-tracking suites:
\begin{enumerate}[leftmargin=1.4em,itemsep=1pt,topsep=2pt]
    \item \textbf{Unwritten Intermediate Concept Readout:} Top-$k$ recovery of unwritten bridge entities and intermediate arithmetic results from $\hat{\mathbf{z}}_s(x)$ compared against direct Logit-Lens projections ($W_{\mathrm{vocab}} \mathbf{s}$) and permuted-state controls.
    \item \textbf{Sign-Guarded Cross-Sweep Causal Steering:} Following \citet{wang2026mamba}, we compute the directional Jacobian pull-back $\mathbf{v}_{\mathrm{steer}} = \mathbf{J}_{s \to \Delta z}^\top$ targeting an alternative candidate token, mask coordinates whose sign disagrees with the local gradient (sign-guarding), inject an $\epsilon$-norm edit into Sweep-1 or $\MemCell$ slots, and measure the \emph{cross-sweep edit survival rate}---the fraction of interventions that successfully flip the final post-Sweep-2 prediction compared against equal-norm random edits and the $18.7\%$ loop-overwrite baseline reported for Ouro \citep{wang2026looped}.
\end{enumerate}

\begin{figure}[!htbp]
    \centering
    \includegraphics[width=\textwidth]{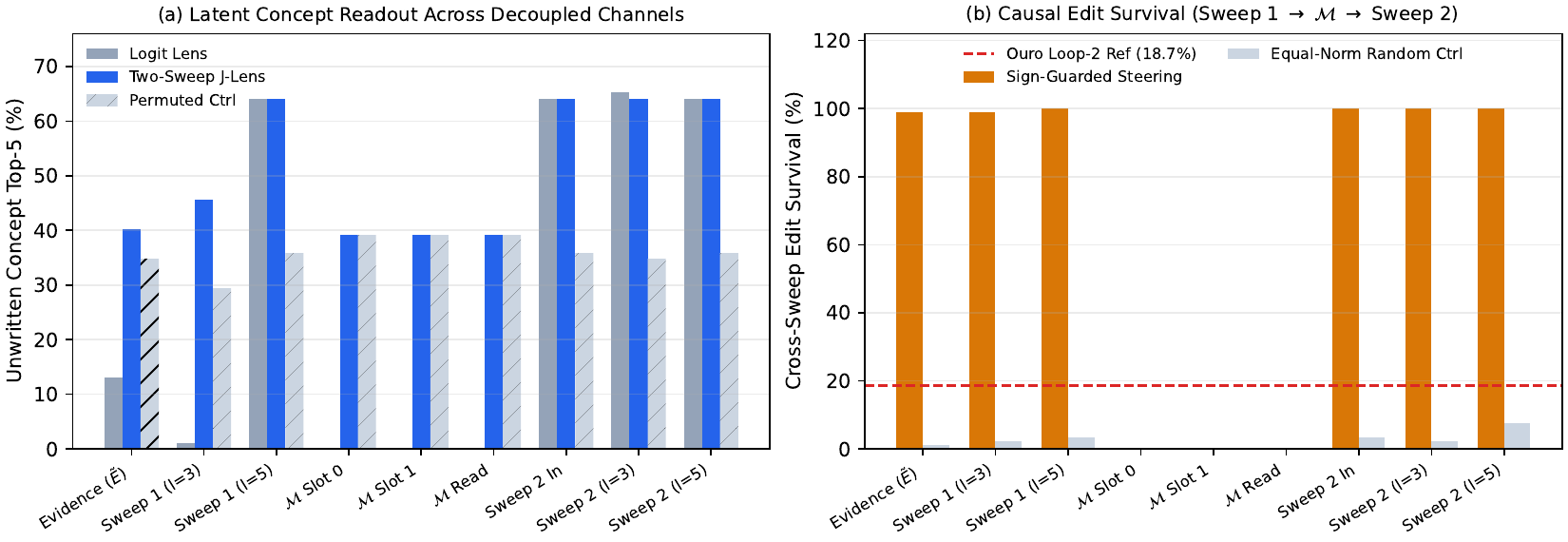}
    \caption{\textbf{Two-Sweep Jacobian Lens readout and cross-sweep causal steering on frozen post-RL $0.88\text{B}$ \ATSA{}.} \emph{(a)} Unwritten intermediate concept Top-5 recovery across all nine decoupled Pass~1, $\MemCell$, and Pass~2 channels compared against direct Logit Lens and permuted-state controls. \emph{(b)} Cross-sweep sign-guarded causal steering flip rate ($\epsilon_{\mathrm{rel}}{=}0.25$) versus equal-norm random perturbations and the $18.7\%$ Ouro homogeneous loop-overwrite baseline \citep{wang2026looped}.}
    \label{fig:jlens}
\end{figure}

\paragraph{Pre-Registered Falsification Criterion and Empirical Findings.}
We treat our interpretability hypothesis as falsified if (a) per-sweep/per-slot Jacobian readout fails to outperform both Logit-Lens and permuted-state controls on intermediate concept recovery, \emph{and} (b) sign-guarded steering fails to exceed equal-norm random perturbations on final answer flip rate. We execute the probe on the frozen post-Agentic-RL $0.88\text{B}$ \ATSA{} checkpoint across $140$ controlled examples ($20$ two-hop factual recall, $60$ two-step arithmetic, $60$ variable-binding state tracking; $48$ stratified calibration prompts covering all $1{,}024$ output basis directions without projection bias and $92$ held-out evaluation prompts, relative edit budget $\epsilon_{\mathrm{rel}}{=}0.25$). Table~\ref{tab:jlens} and Figure~\ref{fig:jlens} report all nine decoupled channels.

\begin{table}[!htbp]
\centering
\caption{\textbf{Unbiased Two-Sweep Jacobian Lens readout and cross-sweep causal edit survival on frozen post-RL $0.88\text{B}$ \ATSA{} ($n_{\mathrm{cal}}{=}48$, $n_{\mathrm{eval}}{=}92$, $\epsilon_{\mathrm{rel}}{=}0.25$).} Columns report Top-5 accuracy on unwritten intermediate concepts (\emph{Inter.}) and final answers (\emph{Final}) for direct Logit Lens, Two-Sweep J-Lens, and permuted-state controls, alongside sign-guarded steering flip rate vs.\ equal-norm random edits (Ouro homogeneous loop-2 reference: $18.7\%$ \citep{wang2026looped}), mean target-logit margin shift $\Delta z$, and one-sided paired Wilcoxon $p$-values.}
\label{tab:jlens}
\scriptsize
\setlength{\tabcolsep}{3.8pt}
\renewcommand{\arraystretch}{1.14}
\resizebox{\textwidth}{!}{%
\begin{tabular}{lcccccccc}
\toprule
\textbf{Latent Channel} & \textbf{Inter.\ LL} & \textbf{Inter.\ J-L} & \textbf{Inter.\ Perm} & \textbf{Final J-L (Perm)} & \textbf{Steer\%} & \textbf{Rand\%} & \textbf{$\Delta z$ (Rand)} & \textbf{$\|\bar{\mathbf{J}}\|_F$} \\
\midrule
Evidence ($\tilde{E}$) & $13.0\%$ & $\mathbf{40.2\%}$ & $34.8\%$ & $\mathbf{58.7\%}$ ($31.5\%$) & $\mathbf{98.9\%}$ & $1.1\%$ & $+5.69$ ($+0.01$)$^{***}$ & $163.0$ \\
Sweep~1 ($l{=}3$) & $1.1\%$ & $\mathbf{45.7\%}$ & $29.3\%$ & $\mathbf{50.0\%}$ ($32.6\%$) & $\mathbf{98.9\%}$ & $2.2\%$ & $+5.87$ ($+0.03$)$^{***}$ & $167.4$ \\
Sweep~1 ($l{=}5$) & $64.1\%$ & $\mathbf{64.1\%}$ & $35.9\%$ & $\mathbf{54.3\%}$ ($32.6\%$) & $\mathbf{100.0\%}$ & $3.3\%$ & $+10.60$ ($-0.03$)$^{***}$ & $144.0$ \\
\midrule
$\MemCell$ Slot~0 ($m_{t,0}$) & $0.0\%$ & $39.1\%$ & $39.1\%$ & $44.6\%$ ($44.6\%$) & $0.0\%$ & $0.0\%$ & $+0.0003$ ($-0.0006$)$^{\text{ns}}$ & $0.036$ \\
$\MemCell$ Slot~1 ($m_{t,1}$) & $0.0\%$ & $39.1\%$ & $39.1\%$ & $44.6\%$ ($44.6\%$) & $0.0\%$ & $0.0\%$ & $+0.0021$ ($-0.0007$)$^{***}$ & $0.092$ \\
$\MemCell$ Read ($p_{\mathrm{mem}}$) & $0.0\%$ & $39.1\%$ & $39.1\%$ & $44.6\%$ ($44.6\%$) & $0.0\%$ & $0.0\%$ & $+0.1194$ ($+0.0005$)$^{***}$ & $143.9$ \\
\midrule
Sweep~2 In ($\tilde{r}^{(0)}$) & $64.1\%$ & $\mathbf{64.1\%}$ & $35.9\%$ & $\mathbf{56.5\%}$ ($35.9\%$) & $\mathbf{100.0\%}$ & $3.3\%$ & $+10.63$ ($-0.10$)$^{***}$ & $144.0$ \\
Sweep~2 ($l{=}3$) & $65.2\%$ & $\mathbf{64.1\%}$ & $34.8\%$ & $\mathbf{55.4\%}$ ($33.7\%$) & $\mathbf{100.0\%}$ & $2.2\%$ & $+10.68$ ($-0.01$)$^{***}$ & $145.9$ \\
Sweep~2 ($l{=}5$) & $64.1\%$ & $\mathbf{64.1\%}$ & $35.9\%$ & $\mathbf{56.5\%}$ ($43.5\%$) & $\mathbf{100.0\%}$ & $7.6\%$ & $+20.61$ ($+0.07$)$^{***}$ & $137.7$ \\
\bottomrule
\end{tabular}%
}
\par\vspace{2pt}\raggedright{\tiny $^{***}p < 10^{-4}$ (paired one-sided Wilcoxon test of steering vs.\ equal-norm random logit shift; exact $p{=}4.1{\times}10^{-17}$ on all non-slot channels and $\MemCell$ Read, $6.1{\times}10^{-5}$ on Slot~1; $^{\text{ns}}p{=}0.18$ on Slot~0).}
\end{table}

Table~\ref{tab:jlens} and Figure~\ref{fig:jlens} pass our pre-registered criterion on both readout and steering while exposing an illuminating structural asymmetry between Sweep~1's residual pathway and $\MemCell$'s additive channel:
\begin{enumerate}[leftmargin=1.5em,itemsep=2pt,topsep=2pt]
    \item \textbf{Unwritten concept recovery where direct Logit Lens is blind:} Inside mid-Pass~1 (\texttt{Sweep~1, $l{=}3$}), raw Logit Lens collapses to $1.1\%$ intermediate ($7.6\%$ final) Top-5 accuracy because Sweep~1 operates in a rotated latent basis. The Two-Sweep Jacobian Lens recovers $45.7\%$ unwritten intermediate concepts ($+44.6$ pp over Logit Lens and $+16.3$ pp over the $29.3\%$ permuted control) and $50.0\%$ final answers ($+17.4$ pp over permuted), while at $\SourceEnc$ output ($\tilde{E}$) final Top-5 readout rises from $19.6\%$ (Logit Lens) and $31.5\%$ (permuted) to $58.7\%$ ($+27.2$ pp). By the end of Sweep~1 ($l{=}5$), representations align with vocabulary space ($64.1\%$ intermediate Top-5 vs.\ $35.9\%$ permuted), and direct Logit-Lens Top-1 accuracy subsequently doubles across Sweep~2 ($6.5\% \to 13.0\%$ from Sweep~2 entry to $l{=}5$).
    \item \textbf{Near-perfect cross-sweep causal edit survival without loop overwrite:} Unlike homogeneous looped Transformers where repeated full-buffer updates reduce edit survival to $18.7\%$ \citep{wang2026looped}, sign-guarded edits injected before Sweep~2 survive cleanly across the Pass~1$\to$Pass~2 boundary: $98.9\%$ from $\tilde{E}$, $98.9\%$ from Sweep~1 ($l{=}3$), and $100.0\%$ from Sweep~1 ($l{=}5$), compared with $1.1\%$--$3.3\%$ for equal-norm random edits ($p{=}4.1{\times}10^{-17}$, mean logit shifts $+5.69$ to $+10.60$ vs.\ $\approx 0$). Consistently, the mean Jacobians at Sweep~1 exit and Sweep~2 entry exhibit $0.9806$ cosine alignment, confirming non-destructive state transport across sweeps.
    \item \textbf{Cross-scale diagnosis of $\MemCell$ gain ($0.88\text{B}$ transfer vs.\ $124\text{M}$ from scratch):} Crucially, our probe explains why $\MemCell$ reduces long-horizon NLL in Table~\ref{tab:postrl}(b) without yet flipping exact multi-digit recall. On the transferred $0.88\text{B}$ model, $\MemCell$ Slot~1 and $\MemCell$ Read produce statistically significant directional steering shifts ($+0.0021$, $p{=}6.1{\times}10^{-5}$ on Slot~1; $+0.1194$, $p{=}4.1{\times}10^{-17}$ on Read; vs.\ non-significant $p{=}0.18$ on Slot~0, with $2.5\times$ larger Jacobian norm on Slot~1), yet $\epsilon_{\mathrm{rel}}{=}0.25$ edits remain sub-threshold for argmax flips ($0.0\%$ survival) and linear readouts stay at the dataset prior ($39.1\%$ vs.\ $39.1\%$ permuted). To separate warm-start transfer inertia from architectural scaling, we replicated the identical unbiased Two-Sweep J-Lens ($n_{\mathrm{cal}}{=}48$, $n_{\mathrm{eval}}{=}92$, $\epsilon_{\mathrm{rel}}{=}0.25$) on our from-scratch \ATSA{}-$124\text{M}$ base model. Two results stand out: first, non-destructive cross-sweep transport replicates completely from scratch---sign-guarded steering survives at $93.5\%$ ($\tilde{E}$), $97.8\%$ (Sweep~1 $l{=}2$), and $98.9\%$ (Sweep~1 $l{=}3$) vs.\ $0.0\%$ equal-norm random edits ($p{=}4.1{\times}10^{-17}$, $\Delta z{=}+9.38$ to $+9.86$), while frontier \texttt{sweep1\_root} exhibits exact $\|\bar{\mathbf{J}}\|_F{=}0.00$, confirming zero same-token leakage through exclusive $\MemCell$. Second, co-training from scratch boosts relative $\MemCell$ slot-to-output Jacobian coupling ($\|\bar{\mathbf{J}}_{\mathrm{slot}}\|_F / \|\bar{\mathbf{J}}_{\mathrm{sweep2\_in}}\|_F$) by $21\times$--$113\times$ over weight-preserving transfer ($2.83\%$ on Slot~0 and $1.35\%$ on Slot~1 vs.\ $0.025\%$ and $0.064\%$ at $0.88\text{B}$), with \emph{both} slots driving highly significant logit shifts ($\Delta z{=}+0.072$ and $+0.038$, $p{=}4.1{\times}10^{-17}$). Nevertheless, single-step argmax flip survival on $\MemCell$ remains $0.0\%$ even from scratch because fixed $\alpha{=}0.1$ caps the $\tanh$-bounded memory injection at $1.89\%$ of the Sweep-1 residual norm (\S\ref{sec:exp_124m}). Replacing fixed $\alpha{=}0.1$ with a learnable or RMS-matched injection scale is therefore directly pinpointed as the highest-leverage next refinement.
\end{enumerate}

\FloatBarrier
\subsection{RQ4: Single-GPU \texorpdfstring{$256\text{K}$}{256K} Streaming Envelope and Margin-Verified Decoding}
\label{sec:exp_systems}

\begin{figure}[!htbp]
    \centering
    \includegraphics[width=\textwidth]{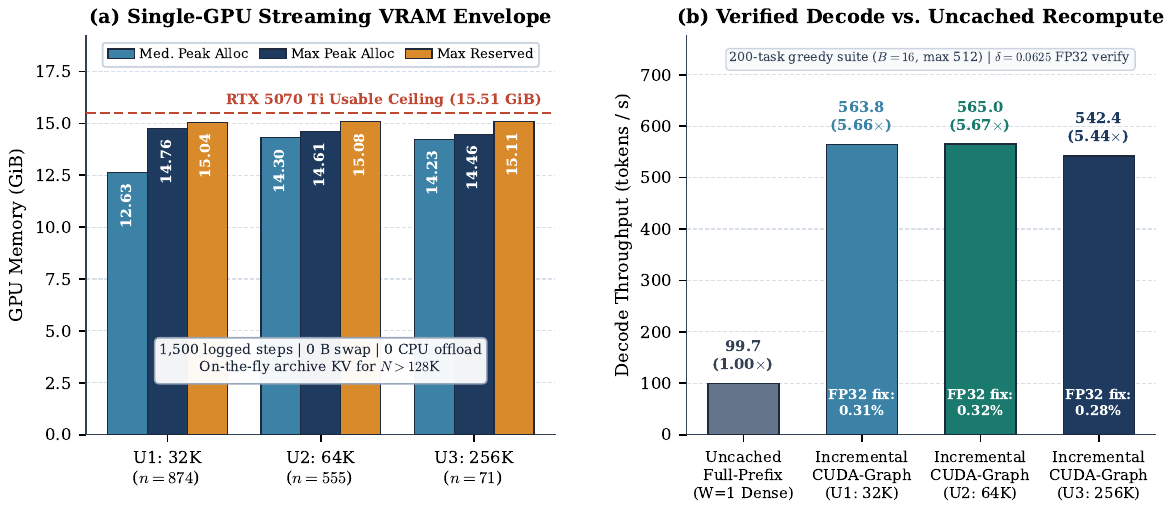}
    \caption{\textbf{Measured single-GPU streaming memory and margin-verified decode throughput.} \emph{(a)} Peak allocated and PyTorch reserved VRAM across all $1{,}500$ logged upcycling steps on one $16\,\text{GiB}$ GPU ($0\,\text{B}$ host swap, zero CPU offload). On-the-fly archive KV recomputation engages automatically above $128\text{K}$, keeping $256\text{K}$ peak allocated VRAM ($14.46\,\text{GiB}$) below $32\text{K}$ ($14.76\,\text{GiB}$). \emph{(b)} Batch-$16$ greedy decode throughput on the $200$-task suite: incremental CUDA-Graph decoding with $\delta{=}0.0625$ FP32 verification achieves $5.44\times$--$5.67\times$ speedup over uncached full-prefix recomputation while correcting $0.28\%$--$0.32\%$ near-tie tokens.}
    \label{fig:systems}
\end{figure}

Table~\ref{tab:systems} and Figure~\ref{fig:systems} present measured GPU memory and decoding telemetry across all $1{,}500$ logged long-context upcycling steps and the $200$-task greedy generation benchmark on one RTX~5070~Ti ($15.51\,\text{GiB}$ usable VRAM).

\begin{table}[!htbp]
\centering
\caption{\textbf{Measured single-GPU VRAM envelope and batch-$16$ greedy decode telemetry.} Training memory spans all $1{,}500$ logged upcycling steps on one RTX~5070~Ti ($15.51\,\text{GiB}$ usable VRAM, $0\,\text{B}$ host swap). Decode throughput compares incremental CUDA-Graph decoding with adaptive FP32 margin verification ($\delta{=}0.0625$) against uncached full-prefix recomputation ($W{=}1$ dense, $99.70\,\text{tok/s}$) on the same $200$-task suite.}
\label{tab:systems}
\scriptsize
\setlength{\tabcolsep}{4.2pt}
\renewcommand{\arraystretch}{1.14}
\resizebox{\textwidth}{!}{%
\begin{tabular}{lccccccc}
\toprule
\textbf{Horizon / Mode} & \textbf{Train tok/s} & \textbf{Alloc Med/Max} & \textbf{Resv Max} & \textbf{Swap} & \textbf{Dec.\ tok/s} & \textbf{vs.\ Uncached} & \textbf{FP32 Verif./Fixed} \\
\midrule
$W{=}1$ Uncached & --- & --- & --- & --- & $99.70$ & $1.00\times$ & --- \\
$32\text{K}$ ($n{=}874$) & $6{,}313$ & $12.63$/$14.76\,\text{GiB}$ & $15.04\,\text{GiB}$ & $0\,\text{B}$ & $563.83$ & $5.66\times$ & $8{,}619$/$194$ ($62.5\text{K}$) \\
$64\text{K}$ ($n{=}555$) & $4{,}352$ & $14.30$/$14.61\,\text{GiB}$ & $15.08\,\text{GiB}$ & $0\,\text{B}$ & $565.04$ & $5.67\times$ & $8{,}873$/$196$ ($61.0\text{K}$) \\
$256\text{K}$ ($n{=}71$) & $3{,}074$ & $14.23$/$14.46\,\text{GiB}$ & $15.11\,\text{GiB}$ & $0\,\text{B}$ & $542.36$ & $5.44\times$ & $9{,}590$/$174$ ($62.0\text{K}$) \\
\bottomrule
\end{tabular}%
}
\end{table}

Across an $8\times$ increase in maximum context length ($32\text{K} \to 256\text{K}$, with packed batches up to $261{,}511$ tokens), peak allocated VRAM remained flat between $14.46\,\text{GiB}$ and $14.76\,\text{GiB}$, peak reserved VRAM stayed $\le 15.11\,\text{GiB}$, and host swap was identically $0\,\text{B}$ on every step. Remarkably, peak allocated VRAM was slightly \emph{lower} at $256\text{K}$ ($14.46\,\text{GiB}$) than at $32\text{K}$ ($14.76\,\text{GiB}$) because on-the-fly archive KV projection activates above $128\text{K}$. Training throughput scaled smoothly from $6{,}313$ to $3{,}074$ input tok/s ($2.05\times$ slowdown for an $8\times$ horizon jump). At inference, incremental CUDA-Graph decoding with active $\SubstepMoE$ reached $542.36$--$565.04\,\text{tok/s}$ ($5.44\times$--$5.67\times$ faster than uncached full-prefix recomputation), with adaptive FP32 margin verification ($\delta{=}0.0625$) inspecting $13.8\%$--$15.5\%$ of tokens and correcting $0.28\%$--$0.32\%$ near-tie greedy flips.

\section{Discussion}
\label{sec:discussion}

\paragraph{Asymmetry and Routed Parameters vs.\ Homogeneous Duplication.}
A unifying lesson emerges across Proposition~\ref{prop:collapse}, our controlled $W{=}1$ vs.\ $W{=}3$ falsification, and our Sweep-2 MoE intervention. Adding extra latent FLOPs by duplicating activations through identical shared weights and pooling them convexly provides no gradient mechanism for specialization; representations contract rapidly toward a single shared manifold ($0.99895$ cosine similarity). By contrast, keeping a single clean workspace ($W{=}1$) while allocating distinct, conditionally routed parameter capacity exclusively to Pass~2 yields progressive causal reliance ($\Delta\mathcal{L}_{\mathrm{MoE}} = -0.01059$ nats at $256\text{K}$) without penalizing Pass~1 reading throughput. More broadly, this suggests that scaling latent-recurrence models benefits less from multiplying parallel shared-weight trajectories than from introducing \emph{asymmetric specialization} between reading, persistent memory maintenance, and sparse target refinement.

\paragraph{Inspectability and Safety of Scratchpad-Free Latent Computation.}
Explicit chain-of-thought remains valuable for human oversight precisely because intermediate steps are projected onto natural language tokens. Scratchpad-free latent recurrence removes that textual surface, making post-hoc transparency tools essential rather than optional. Unlike homogeneous looped models where each iteration overwrites a single residual buffer \citep{wang2026looped}, \ATSA{}'s explicit separation between the read-only causal archive, the additive FP32 prefix memory $\MemCell$, and Sweep-2 refinement creates structured inspection points for Jacobian-based probes. Even when Jacobian lenses decode unwritten intermediate concepts, however, linear local projections remain an approximate window into nonlinear computation; high-stakes deployments of latent-recurrence models should continue to pair internal probes with external verifiers or auditable outputs.

\paragraph{Scope and Calibrated Limitations.}
Several methodological boundaries frame our findings. First, in our controlled $124\text{M}$ pretraining ablation (\S\ref{sec:exp_124m}), dense next-token training ($M{=}N$) incurs a $1.50\times$ throughput overhead relative to a single-pass hybrid while matching it closely in perplexity ($28.70$ vs.\ $28.52$), and cross-scale J-Lens probing (\S\ref{sec:exp_jlens}) reveals that fixed $\alpha{=}0.1$ restricts $\MemCell$ injection amplitude to $<2\%$ of the residual norm even from scratch; thus \ATSA{}'s primary compute advantage lies in asymmetric target-selective regimes ($M \ll N$) and future variants should learn $\alpha$ directly. Second, in the staged $0.88\text{B}$ sparse-upcycling curriculum, context horizon ($32\text{K} \to 64\text{K} \to 256\text{K}$) covaries with cumulative optimization tokens ($268.9\text{M} \to 542.5\text{M}$), and the $256\text{K}$ stage completed $24.9\%$ of its epoch; hence the growing \texttt{Experts-Off} loss delta demonstrates emerging causal reliance across training rather than isolating sequence length alone. Third, while the $124\text{M}$ from-scratch study strictly controls for backbone, data, and compute across all three baselines, the scaled $0.88\text{B}$ study in this preprint evaluates \ATSA{}'s weight-preserving transfer without a matching $0.88\text{B}$ single-pass post-training control trained on identical SFT and RL budgets; executing that matched post-training baseline (and extending $124\text{M}$ runs to multi-seed longer horizons) is our top priority for the subsequent journal revision. Fourth, scaled training runs reflect single seeds due to single-GPU compute constraints; external multimodal evaluation so far spans vision-indispensable image benchmarks (MMStar, MMMU-Pro, CharXiv) and ChartQA/grounding rather than dedicated long-video or audio benchmarks, and visual grounding exhibited prior-box shortcut collapse under single-turn RLVR. Fifth, while post-RL results establish substantial gains on verifiable formal proofs, Python debugging, GSM-Symbolic, and OOD multi-turn harness transfer, strict zero-scratchpad accuracy on hard post-cutoff competition suites (LiveCodeBench~v5/v6, Lean~4 Verina~2026) and exact $32\text{K}$ multi-digit register recall remains $0.0\%$ at $0.88\text{B}$ scale, marking clear boundaries for sub-billion-parameter latent computation.

\section{Conclusion and Future Work}
\label{sec:conclusion}

We presented the Asymmetric Two-Sweep Architecture (\ATSA{}), demonstrating that sequence reading and target-selective latent recurrence can be cleanly decoupled into an $O(N)$ reading and FP32 prefix-archiving pass followed by a target-only refinement pass over shared procedure weights and Sweep-2-only sparse MoE experts. Both our theoretical diagnostics (\texttt{bfloat16} EMA stagnation and shared-weight multi-workspace collinear collapse) and our exact streaming primitives show that asymmetric latent recurrence is practical even within a single $16\,\text{GiB}$ GPU up to $256\text{K}$ tokens. Alongside our controlled $124\text{M}$ from-scratch ablation and $0.88\text{B}$ post-RL benchmarks, our Two-Sweep Jacobian Lens provides a falsifiable framework for auditing what decoupled latent workspaces remember and refine across sweeps. Future work includes training an apples-to-apples single-pass post-training control at $0.88\text{B}$ scale, extending \ATSA{} to adaptive per-token Pass-2 step counts, and conducting comprehensive multimodal evaluations across long-video and audio benchmarks.

\subsubsection*{Broader Impact Statement}
Enabling $256\text{K}$-token training and inference for sub-billion-parameter hybrid models on a single consumer $16\,\text{GiB}$ GPU lowers the hardware barrier for independent academic research and reproducible long-context modeling. At the same time, latent computation without explicit textual scratchpads reduces human auditability of intermediate reasoning steps relative to chain-of-thought. Although mechanistic tools such as our Two-Sweep Jacobian Lens improve post-hoc visibility into hidden memory states, they do not guarantee faithful oversight; deployment in safety-critical domains should rely on external verification, human supervision, and auditable outputs rather than opaque internal states alone.

\bibliography{references}
\bibliographystyle{tmlr}

\clearpage
\appendix

\section{Exact Streaming Derivations and Adjoint Proofs}
\label{app:exact_streaming}

\subsection{Boundary-Carry Segmented FP32 Prefix Scan and Exact Reverse Adjoint}

Consider the segmented affine recurrence over a packed sequence of length $N$ partitioned into contiguous chunks $\mathcal{C}_c = \{t_c, \dots, t_{c+1}-1\}$ of size at most $B_{\mathrm{scan}}$ (for each memory slot $k \in \{0, \dots, K_{\mathrm{slot}}-1\}$):
\begin{equation}
    a_{t,k} = \begin{cases} 0, & \mathrm{is\_start}_t = 1, \\ 1 - \beta_{t,k}, & \mathrm{is\_start}_t = 0, \end{cases}
    \qquad
    b_{t,k} = \beta_{t,k} \, p_t,
    \qquad
    s_{t,k} = a_{t,k} s_{t-1,k} + b_{t,k},
    \label{eq:app_scan_fwd}
\end{equation}
with exclusive prefix output $m_{t,k} = \mathbf{0}$ if $\mathrm{is\_start}_t = 1$ and $m_{t,k} = s_{t-1,k}$ otherwise.

\paragraph{Forward Exactness.}
For chunk $c$ starting at $t_c$ with incoming boundary carry $c_k^{(c)} = s_{t_c - 1, k}$ (and $c_k^{(0)} = \mathbf{0}$), modifying only the first additive term inside chunk $c$ via $\tilde{b}_{t_c, k} = b_{t_c, k} + a_{t_c, k} c_k^{(c)}$ and running an isolated inclusive parallel scan \citep{blelloch1990prefix} over $\mathcal{C}_c$ yields $\tilde{s}_{t_c, k} = a_{t_c, k} s_{t_c-1, k} + b_{t_c, k} = s_{t_c, k}$, and by induction $\tilde{s}_{t,k} = s_{t,k}$ for all $t \in \mathcal{C}_c$. Saving only $\{c_k^{(c)}\}_{c=0}^{C-1}$ requires $C \times 2 \times 1{,}024 \times 4\,\text{B} \le 128\,\text{KiB}$ at $N = 256\text{K}$ ($B_{\mathrm{scan}}{=}16{,}384$).

\paragraph{Exact Reverse-Scan Adjoint.}
Let $G_{t,k} = \partial \mathcal{L} / \partial m_{t,k}$ be the sparse upstream gradient injected only at target positions $t \in \mathcal{I}$ ($G_{t,k} = \mathbf{0}$ for $t \notin \mathcal{I}$). Because $s_{t,k}$ feeds both $m_{t+1,k}$ (when $\mathrm{is\_start}_{t+1} = 0$) and $s_{t+1,k}$ via $a_{t+1,k}$, the total adjoint $\lambda_{t,k} = \mathrm{d}\mathcal{L}/\mathrm{d}s_{t,k}$ satisfies
\begin{equation}
    \lambda_{t,k} = a_{t+1,k} \lambda_{t+1,k} + \mathbb{I}[\neg\mathrm{is\_start}_{t+1}] \, G_{t+1,k},
    \qquad
    \lambda_{N-1, k} = \mathbf{0}.
    \label{eq:app_scan_bwd}
\end{equation}
Iterating chunks in reverse $c = C-1, \dots, 0$ with boundary adjoint carry $\bar{c}_k^{(c)} = \lambda_{t_{c+1}, k}$ ($\bar{c}_k^{(C-1)} = \mathbf{0}$), we replay chunk $c$'s forward scan from saved carry $c_k^{(c)}$ to recover $m_{t,k}$ exactly, inject $a_{t_{c+1}, k}\bar{c}_k^{(c)}$ at the chunk tail, and execute a reverse parallel affine scan on $\mathcal{C}_c$. Exact parameter gradients follow immediately:
\begin{equation}
    \frac{\partial \mathcal{L}}{\partial \beta_{t,k}} = \bigl\langle \lambda_{t,k},\, p_t - m_{t,k} \bigr\rangle,
    \qquad
    \frac{\partial \mathcal{L}}{\partial p_t} = \sum_{k=0}^{K_{\mathrm{slot}}-1} \beta_{t,k} \, \lambda_{t,k}.
    \label{eq:app_scan_grads}
\end{equation}
Both passes are algebraically identical to an unchunked full-sequence FP32 scan while keeping working memory $O(B_{\mathrm{scan}} d)$.

\subsection{Key-Tiled Online-Softmax Archive Attention and On-the-Fly Recomputation}

For a query block $Q \in \mathbb{R}^{B_Q \times H_q \times d_h}$ attending causally over archive keys and values partitioned into tiles $\{(K_j, V_j)\}_{j=1}^{J}$ of size $B_K$, each tile invokes FlashAttention-2 \citep{dao2024flashattention2} to return $(O_j, \ell_j)$ and merges via online log-sum-exp reduction \citep{milakov2018online}:
\begin{align}
    \ell_{\mathrm{new}} &= \log\bigl(e^{\ell - m} + e^{\ell_j - m}\bigr) + m,
    \qquad m = \max(\ell, \ell_j), \\
    O_{\mathrm{new}} &= e^{\ell - \ell_{\mathrm{new}}} O + e^{\ell_j - \ell_{\mathrm{new}}} O_j.
\end{align}
Storing only $(O_{\mathrm{final}}, \ell_{\mathrm{final}})$ enables exact tile-independent backward recomputation with $\mathrm{d}Q = \sum_j \mathrm{d}Q_j$. Above $128\text{K}$ tokens, each tile projects $(K_j, V_j)$ on-the-fly from $\tilde{E}_j$ in both forward and backward passes, eliminating the $5.0\,\text{GiB}$ full-archive activation and gradient buffers at $256\text{K}$.

\section{Proofs of Propositions}
\label{app:proofs}

\begin{proof}[Proof of Proposition~\ref{prop:stagnation} (IEEE-754 \texttt{bfloat16} EMA Stagnation)]
In IEEE-754 \texttt{bfloat16} (sign $1$ bit, exponent $8$ bits, explicit significand $7$ bits, precision $p = 8$, unit roundoff $u = 2^{-8}$), any nonzero normal number $s_{t-1}$ with binary exponent $e = \lfloor \log_2 |s_{t-1}| \rfloor$ satisfies $2^e \le |s_{t-1}| < 2^{e+1}$ and has spacing $\ulp(s_{t-1}) = 2^{e-7}$ \citep{higham2002accuracy}. Under round-to-nearest-even arithmetic, every real $y$ satisfying $|y - s_{t-1}| < \frac{1}{2}\ulp(s_{t-1}) = 2^{e-8}$ rounds identically to $s_{t-1}$. Writing $y = (1-\beta)s_{t-1} + \beta p_t = s_{t-1} + \beta(p_t - s_{t-1})$, we have $|y - s_{t-1}| = \beta|p_t - s_{t-1}| \le \beta(|s_{t-1}| + |p_t|)$. At the worst-case boundary $|s_{t-1}| = 2^e$, the condition $\beta < 2^{-8} / (1 + |p_t|/|s_{t-1}|)$ implies $\beta(|s_{t-1}| + |p_t|) < 2^{e-8} = \frac{1}{2}\ulp(s_{t-1})$, guaranteeing $\operatorname{fl}(y) = s_{t-1}$. For $|p_t| \le |s_{t-1}|$, this yields $\beta < 2^{-9} \approx 1.953 \times 10^{-3}$ in \texttt{bfloat16}. Repeating for IEEE-754 \texttt{float32} ($p = 24$, $u = 2^{-24}$) yields $2^{-25} \approx 2.980 \times 10^{-8}$, smaller by $2^{16} = 65{,}536\times$.
\end{proof}

\begin{proof}[Proof of Proposition~\ref{prop:collapse} (Convex Aggregation and Collinear Terminal Gradients)]
Let $\bar{h} = \sum_{w=1}^{W} \pi_w h_w$ with $\pi \in \Delta^W$, logits $\mathbf{z} = W_{\mathrm{out}}\bar{h} \in \mathbb{R}^V$, and cross-entropy loss $\mathcal{L}(\mathbf{z}) = -\mathbf{z}_{y^*} + \log \sum_{v=1}^V e^{\mathbf{z}_v}$.
\begin{enumerate}[leftmargin=1.5em,itemsep=2pt,topsep=2pt]
    \item \emph{Direct gradient collinearity:} Holding $\pi$ fixed,
    \begin{equation}
        \frac{\partial \mathcal{L}}{\partial h_w}\Big|_{\pi\text{ fixed}}
        = \Bigl(\frac{\partial \bar{h}}{\partial h_w}\Bigr)^{\!\top} \nabla_{\bar{h}}\mathcal{L}
        = \pi_w \, W_{\mathrm{out}}^\top \bigl(\Softmax(\mathbf{z}) - \mathbf{e}_{y^*}\bigr)
        = \pi_w \, g_{\bar{h}},
    \end{equation}
    which is strictly collinear across all $w \in \{1,\dots,W\}$. Pushing perturbed trajectories through the same shared map $\Phi_\theta$ along the identical descent direction contracts distinct workspaces onto a shared representation rather than promoting orthogonal specialization.
    \item \emph{Jensen bound:} Because log-sum-exp is convex on $\mathbb{R}^V$, $h \mapsto \mathcal{L}(W_{\mathrm{out}} h)$ is convex on $\mathbb{R}^d$, so $\mathcal{L}(W_{\mathrm{out}}\sum_w \pi_w h_w) \le \sum_w \pi_w \mathcal{L}(W_{\mathrm{out}} h_w)$ with equality when $h_1 = \dots = h_W$. Minimizing the right-hand side over $\pi \in \Delta^W$ selects $\arg\min_w \mathcal{L}(W_{\mathrm{out}} h_w)$; thus convex pooling can only strictly beat a single branch if branches exhibit complementary, canceling logit errors, which collinear shared-weight gradients do not incentivize.
\end{enumerate}
\end{proof}

\section{Model Instantiations and Parameter Accounting}
\label{app:instantiations}

\subsection{Controlled \texorpdfstring{$124\text{M}$}{124M} From-Scratch Suite}

Table~\ref{tab:arch124m} details the three strictly matched $\approx 124\text{M}$-parameter architectures used in \S\ref{sec:exp_124m}. All three models share the GPT-2 BPE vocabulary padded to $V{=}50{,}304$ for tensor-core alignment, tied input/output embeddings, hidden width $d{=}768$, RMSNorm ($\epsilon{=}10^{-6}$), SwiGLU MLPs, partial RoPE ($d_{\mathrm{rope}}{=}64$), and QK-RMSNorm, and were trained for $3{,}815$ steps ($1{,}000{,}079{,}360$ tokens at $262{,}144$ tokens/step, sequence length $2{,}048$, cosine LR $6.0{\times}10^{-4} \to 6.0{\times}10^{-5}$ with $3\%$ linear warmup, weight decay $0.1$ on $\ge 2\text{D}$ non-embedding weights, BF16 parameters with TorchAO \texttt{AdamW8bit} stochastic rounding, $\beta_1{=}0.9, \beta_2{=}0.95$, global gradient clip $1.0$, seed $20261212$, $0\,\text{B}$ swap). Micro-batch $\times$ accumulation was $(16{\times}8)$ for Modern Transformer ($84.5\text{K}$ tok/s, $11.85\,\text{GiB}$ peak) and Single-Pass Hybrid ($81.7\text{K}$ tok/s, $12.99\,\text{GiB}$ peak), and $(4{\times}32)$ for \ATSA{}-$124\text{M}$ ($54.6\text{K}$ tok/s, $6.86\,\text{GiB}$ peak), preserving bit-identical global batch sequences at every step. Parameter budgets are matched within $<0.3\%$ across all three variants.

\begin{table}[H]
\centering
\caption{\textbf{Strictly matched $124\text{M}$ architecture configurations for the FineWeb-Edu $1.0\text{B}$ ablation.}}
\label{tab:arch124m}
\scriptsize
\setlength{\tabcolsep}{4.2pt}
\renewcommand{\arraystretch}{1.14}
\resizebox{\textwidth}{!}{%
\begin{tabular}{lccccccc}
\toprule
\textbf{Variant} & \textbf{L} & \textbf{$d$} & \textbf{FFN} & \textbf{Heads ($Q$/$KV$)} & \textbf{Backbone} & \textbf{Sweep~2 / $\MemCell$} & \textbf{Params} \\
\midrule
Modern Transformer & $12$ & $768$ & $2{,}176$ & $12$/$4$ ($d_h{=}64$) & $12\times$ GQA & No & $124.77\text{M}$ \\
Single-Pass Hybrid & $12$ & $768$ & $1{,}920$ & $12$/$4$ ($d_h{=}64$) & $9\times$ GDN + $3\times$ GQA & No & $125.02\text{M}$ \\
\textbf{\ATSA{}-$124\text{M}$} & $12$ & $768$ & $1{,}824$ & $12$/$4$ ($d_h{=}64$) & $\SourceEnc$: $9$ GDN; $\ProcLib$: $3$ GQA & Yes ($2$-slot FP32) & $124.76\text{M}$ \\
\bottomrule
\end{tabular}%
}
\end{table}

\subsection{Scaled \texorpdfstring{$0.88\text{B}$}{0.88B} Weight-Preserving Instantiation}

Table~\ref{tab:params} provides the audited parameter and tensor breakdown of the scaled $0.88\text{B}$ \ATSA{} model initialized from a $24$-layer $3{:}1$ hybrid trunk ($d{=}1{,}024$, FFN width $3{,}584$, $8$ query heads and $2$ KV heads of dimension $d_h{=}256$, partial RoPE $d_{\mathrm{rope}}{=}64$ with $\theta{=}10^7$, vocabulary $V{=}248{,}320$, stem local window $256$). Frozen perceptual towers ($12$-layer ViT, $d{=}768$, and $12$-layer Whisper-Small \citep{radford2023whisper}, $d{=}768$) are evaluated in inference mode externally.

\begin{table}[H]
\centering
\caption{\textbf{Exact parameter and tensor accounting for the scaled $0.88\text{B}$ \ATSA{} instantiation ($401$ tensors total).}}
\label{tab:params}
\footnotesize
\setlength{\tabcolsep}{4.5pt}
\renewcommand{\arraystretch}{1.12}
\begin{tabularx}{\textwidth}{lYrrl}
\toprule
\textbf{Subsystem} & \textbf{Composition} & \textbf{Tensors} & \textbf{Params} & \textbf{Active Scope} \\
\midrule
Tied Embed / Head & $V{=}248{,}320$, $d{=}1{,}024$ & $1$ & $254{,}279{,}680$ & $N$ (emb) / $M$ (head) \\
Source Encoder ($\SourceEnc$) & Stem $0..3$ + $15\times$ GDN ($19$L) & $263$ & $406{,}349{,}120$ & Pass~1 (all $N$) \\
Shared Procedure ($\ProcLib_{1..5}$) & $5\times$ GQA+SwiGLU ($\{7,11,15,19,23\}$) & $55$ & $91{,}763{,}200$ & Pass~1 ($N$) \& Pass~2 ($M$) \\
Controller + Final Norm & Scratchpad, goal, mix, terminal & $25$ & $5{,}294{,}125$ & Pass~1 ($N$) \& Pass~2 ($M$) \\
Prefix Memory ($\MemCell$) & $2$ FP32 slots, gate, projection & $4$ & $1{,}051{,}649$ & Pass~1 write / Pass~2 read \\
\midrule
\multicolumn{2}{l}{\emph{Subtotal: Inherited Language Backbone}} & $348$ & $758{,}737{,}774$ & --- \\
\midrule
Visual \& Audio Mergers & $2{\times}2$ ViT ($12.59\text{M}$) + $25\,\text{Hz}$ Audio ($5.25\text{M}$) & $12$ & $17{,}836{,}032$ & Media tokens only \\
Dual $3$D-RoPE Readers & $\ReaderGist$ ($2.63\text{M}$) + $\ReaderFov$ ($2.63\text{M}$) & $16$ & $5{,}255{,}184$ & Pass~1 ($N$) / Pass~2 ($M$) \\
\midrule
\multicolumn{2}{l}{\emph{Subtotal: Dense Multimodal Core (Pass~1 Active)}} & $376$ & $781{,}828{,}990$ & Pass~1 ($781.83\text{M}$) \\
\midrule
Sweep-2 MoE ($\SubstepMoE$) & $5$ blocks $\times$ $24$ exp.\ ($d_{\mathrm{exp}}{=}256$, Top-$4$) & $25$ & $94{,}495{,}440$ & Pass~2 ($+15.85\text{M}$ active) \\
\midrule
\textbf{Complete \ATSA{}} & \textbf{Dense Core + Sweep-2 MoE} & $\mathbf{401}$ & $\mathbf{876{,}324{,}430}$ & $\mathbf{781.83\text{M}}$ / $\mathbf{+15.85\text{M}}$ \\
\bottomrule
\end{tabularx}
\end{table}

\section{Training Schedules, Hyperparameters, and Systems Details}
\label{app:hyperparams}

Table~\ref{tab:hparams} records the complete multi-stage warm-start and sparse-upcycling schedule for the $0.88\text{B}$ instantiation. All runs used BF16 parameters/activations, FP32 norms/reductions, TorchAO \texttt{AdamW8bit} ($\beta_1{=}0.9$, $\beta_2{=}0.999$, $\epsilon{=}10^{-8}$, weight decay $0.01$, block size $256$, BF16 stochastic rounding), global gradient clipping $1.0$, and strict zero-swap host memory isolation on one RTX~5070~Ti ($15.51\,\text{GiB}$ usable VRAM).

\begin{table}[H]
\centering
\caption{\textbf{Audited multi-stage training schedule and hyperparameters for the scaled $0.88\text{B}$ model.}}
\label{tab:hparams}
\scriptsize
\setlength{\tabcolsep}{4.5pt}
\renewcommand{\arraystretch}{1.22}
\begin{tabularx}{\textwidth}{L{2.25cm} c l r >{\hsize=1.15\hsize}Y >{\hsize=0.85\hsize}Y}
\toprule
\textbf{Stage} & \textbf{Horiz.} & \textbf{Steps} & \textbf{Trainable} & \textbf{LR Schedule} & \textbf{Time / Notes} \\
\midrule
Perception Align & $8\text{K}$ & $20{,}000$ & $23.09\text{M}$ & Const.\ $5.0{\times}10^{-5}$ & Language trunk frozen \\
Joint Dense SFT & $8\text{K}$ & $40{,}000$ & $781.83\text{M}$ & $1.0{\times}10^{-5}$ bridges;\newline $5.0{\times}10^{-6}$ trunk & Multimodal packed SFT \\
Dense LC Warm-up & $32\text{K}$ & $6{,}000$ & $781.83\text{M}$ & $8.0{\times}10^{-6}$ ($0.5\times$ trunk) & Dense curriculum \\
Dense LC Warm-up & $64\text{K}$ & $4{,}000$ & $781.83\text{M}$ & $6.0{\times}10^{-6}$ ($0.5\times$ trunk) & Dense curriculum \\
Dense LC Warm-up & $256\text{K}$ & $2{,}500$ & $781.83\text{M}$ & $5.0{\times}10^{-6}$ ($2.5{\times}10^{-6}$ trunk) & Dense parent checkpoint \\
\midrule
Sparse Upcycle U1 & $32\text{K}$ & $16{,}731$ ($100\%$) & $876.32\text{M}$ & MoE $1.2{\to}0.5{\times}10^{-4}$;\newline ctrl $1.5{\to}0.8{\times}10^{-5}$;\newline base $4.0{\to}2.5{\times}10^{-6}$ & $11.83\,\text{h}$; $\eta_{\mathrm{bal}}{=}10^{-3}$ \\
\addlinespace[2pt]
Sparse Upcycle U2 & $64\text{K}$ & $11{,}000$ ($100\%$) & $876.32\text{M}$ & MoE $5.0{\to}2.5{\times}10^{-5}$;\newline ctrl $8.0{\to}5.0{\times}10^{-6}$;\newline base $2.5{\to}1.8{\times}10^{-6}$ & $12.74\,\text{h}$; $\eta_{\mathrm{bal}}{=}5{\times}10^{-4}$ \\
\addlinespace[2pt]
Sparse Upcycle U3 & $256\text{K}$ & $1{,}200$ ($24.9\%$) & $876.32\text{M}$ & MoE $2.5{\to}1.0{\times}10^{-5}$;\newline ctrl $5.0{\to}2.5{\times}10^{-6}$;\newline base $1.8{\to}1.0{\times}10^{-6}$ & $6.69\,\text{h}$; $\eta_{\mathrm{bal}}{=}2{\times}10^{-4}$ \\
\midrule
Single-Turn RLVR & $1.6\text{K}$ & $3{,}331$ ($100\%$) & $876.32\text{M}$ & Const.\ $1.5{\times}10^{-6}$\newline ($0.2{\times}$ $\SourceEnc$, $0{\times}$ embed) & $44{,}059$ tasks; RLOO + SFT/CPT replay; Pareto Slerp $\alpha{=}0.75$ \\
\addlinespace[2pt]
Multi-Turn Agentic RL & $3\text{K}$ & $1{,}029$ ($100\%$) & $876.32\text{M}$ & $192$-step warmup $1.2{\times}10^{-5}$;\newline RL $1.5{\times}10^{-6}$ & $13{,}923$ tasks; $\beta_{\mathrm{KL}}{=}0.05$; pure verified reward after step $150$; SFT/CPT/Math replay \\
\bottomrule
\end{tabularx}
\end{table}

\paragraph{Packed Multimodal Batch Caps and Exact Streaming Thresholds.}
During sparse upcycling, packed shards enforce per-batch caps of $\le 256$ episodes, $\le 64$ images ($\le 640\,\text{px}$), $\le 16$ videos ($\le 448\,\text{px}$), and $\le 32$ audio clips (dev caps: $\le 32$ images, $\le 8$ videos, $\le 32$ audios). Exact streaming uses fixed thresholds: auto-chunking threshold $16{,}384$, Source Encoder GDN chunk $16{,}384$ (checkpoint group $4$ at $32\text{K}$--$64\text{K}$, $7$ at $256\text{K}$), Sweep~1 query chunk $8{,}192$, FP32 memory scan chunk $16{,}384$, on-the-fly archive KV threshold $131{,}072$ ($128\text{K}$), archive key tile $65{,}536$, Sweep~2 active query chunk $4{,}096$, Sweep~2 key tile $65{,}536$, sharded Triton cross-entropy row tile $1{,}024$, and greedy decode adaptive FP32 verification margin $\delta = 0.0625$.

\paragraph{Custom Triton Kernels.}
Performance-critical operators are implemented as deterministic Triton kernels: (i) $1{,}024$-row sharded online-softmax cross-entropy (forward and exact backward), (ii) RMSNorm and gated RMSNorm (forward and backward), (iii) partial-RoPE ($d_{\mathrm{rope}}{=}64$) forward/backward and stateless decode variant, and (iv) packed and router-weighted SwiGLU kernels paired with SM120 grouped GEMMs during training and batched small-token matrix multiplications during low-batch ($B \le 64$) CUDA-Graph decoding.

\section{Code Availability and Reproducibility}
\label{app:code}

All source code, custom Triton kernels, training entrypoints, evaluation harnesses, and unit/CUDA test suites accompanying this work are publicly available under the Apache License~2.0 at:
\begin{center}
    \RepoURL{}
\end{center}
The repository is organized around four self-contained modules:
\begin{itemize}[leftmargin=1.4em,itemsep=2pt,topsep=2pt]
    \item \textbf{Core \ATSA{} Engine \& Streaming Kernels (\nolinkurl{src/}):} Modular two-sweep core (\nolinkurl{src/core/}), Sweep-2-only auxiliary-loss-free SwiGLU MoE (\nolinkurl{src/omni_substep_moe.py}), deterministic Triton kernels (\nolinkurl{src/omni_triton_kernels.py}), out-of-band multimodal readers (\nolinkurl{src/omni_vision.py}, \nolinkurl{src/omni_audio.py}, \nolinkurl{src/omni_model.py}), incremental CUDA-Graph decoding with adaptive FP32 margin verification (\nolinkurl{src/omni_decode*.py}), and sandboxed RLVR/Agentic RL verifiers (\nolinkurl{src/rlvr_*.py}, \nolinkurl{src/agentic_rl.py}).
    \item \textbf{Controlled $124\text{M}$ Ablation \& Two-Sweep Jacobian Lens (\nolinkurl{tools/}):} Matched three-way $124\text{M}$ pretraining and fused SM120 kernels (\nolinkurl{tools/pretrain_124m_ablation.py}, \nolinkurl{tools/triton_124m_kernels.py}), unified perplexity/zero-shot/state-hop evaluation (\nolinkurl{tools/eval_124m_ablation.py}), unbiased stratified Two-Sweep Jacobian Lens (\nolinkurl{tools/atsa_jlens.py}), and contamination-free/stage-progression evaluation suites (\nolinkurl{tools/eval_stage_progression.py}, \nolinkurl{tools/eval_contamination_free.py}, \nolinkurl{tools/eval_memory_state_tracking.py}).
    \item \textbf{Stage-Isolated $0.88\text{B}$ Training Pipelines (\nolinkurl{stages/}):} Perception alignment, dense SFT, three-horizon sparse MoE upcycling (\nolinkurl{stages/stage2_omni_sft/train_2c_moe_upcycle.py}), single-turn RLVR, and multi-turn agentic RL (\nolinkurl{stages/stage4_rl/}).
    \item \textbf{Verification Suite (\nolinkurl{tests/}):} Unit and CUDA integration tests validating kernel parity, exclusive FP32 prefix-scan exactness, causal masking, unbiased Jacobian-lens projection, reward integrity, and incremental-vs-full-prefix decode equivalence.
\end{itemize}

\end{document}